\documentclass{article}

\usepackage{PRIMEarxiv}

\usepackage[utf8]{inputenc} % allow utf-8 input
\usepackage[T1]{fontenc}    % use 8-bit T1 fonts
\usepackage{float}          % must precede hyperref (algorithm loads it)
\usepackage{hyperref}       % hyperlinks
\usepackage{url}            % simple URL typesetting
\usepackage{booktabs}       % professional-quality tables
\usepackage{amsfonts}       % blackboard math symbols
\usepackage{nicefrac}       % compact symbols for 1/2, etc.
\usepackage{microtype}      % microtypography
\usepackage{lipsum}
\usepackage{fancyhdr}       % header
\usepackage{graphicx}       % graphics
\graphicspath{{media/}}     % organize your images and other figures under media/ folder

\usepackage{amsmath,amssymb,amsthm} % equation/align, symbols, theorem environments
\usepackage{bm}                     % bold math
\usepackage{algorithm}              % algorithm float
\usepackage{algorithmic}            % pseudocode
\usepackage{tabularx}               % tables with wrapped columns
\usepackage{array}                  % column types
\usepackage{tikz}                   % architecture figure
\usetikzlibrary{arrows.meta,positioning,calc}
\usepackage{listings}               % code in Appendix A
\newif\iffulllisting
\fulllistingfalse  % true: print anc/verify_brain_vpa.py in Appendix A (local builds only)

\hypersetup{
  pdftitle={Brain-VPA: A Unified Eight-Part Cortico-Cerebellar Architecture for Multi-Rate Embodied Control},
  pdfauthor={Yeonseok Lee},
}

\newtheorem{proposition}{Proposition}
\newtheorem{lemma}{Lemma}
\newtheorem{corollary}{Corollary}
\theoremstyle{definition}

\newtheorem{hypothesis}{Hypothesis}
\theoremstyle{remark}

\newcommand{\sysname}{Brain-VPA}

\newcommand{\R}{\mathbb{R}}
\newcommand{\Exp}{\mathbb{E}}
\newcommand{\Prob}{\mathbb{P}}
\newcommand{\norm}[1]{\lVert #1 \rVert}
\newcommand{\bnorm}[1]{\big\lVert #1 \big\rVert}
\newcommand{\abs}[1]{\lvert #1 \rvert}
\newcommand{\ind}[1]{\mathbf{1}\!\left[#1\right]}
\newcommand{\sg}{\operatorname{sg}}
\newcommand{\Embed}{\operatorname{Embed}}
\newcommand{\Concat}{\operatorname{Concat}}
\newcommand{\rank}{\operatorname{rank}}
\newcommand{\diag}{\operatorname{diag}}
\newcommand{\BW}{\mathrm{BW}}
\newcommand{\cU}{\mathcal{U}}
\newcommand{\cM}{\mathcal{M}}
\newcommand{\cC}{\mathcal{C}}
\newcommand{\cG}{\mathcal{G}}
\newcommand{\cI}{\mathcal{I}}
\newcommand{\zg}[1]{z_g^{(#1)}}
\newcommand{\sbar}{\bar{\sigma}}
\newcommand{\gbar}{\bar{\gamma}^{\star}}
\newcommand{\abar}{\bar{a}}
\DeclareMathOperator*{\argmax}{arg\,max}
\DeclareMathOperator*{\argmin}{arg\,min}
\newcolumntype{Y}{>{\raggedright\arraybackslash}X}
\newcolumntype{L}[1]{>{\raggedright\arraybackslash}p{#1}}

\title{\sysname: A Unified Eight-Part Cortico-Cerebellar Architecture for Multi-Rate Embodied Control
\thanks{\textit{\underline{Citation}}:
\textbf{Y. Lee. \sysname: A Unified Eight-Part Cortico-Cerebellar Architecture for Multi-Rate Embodied Control. Preprint, December 2026.}}
}

\author{
  Yeonseok Lee \\
  SLING AI Inc. \\
  Incheon, Republic of Korea \\
  \texttt{ylee@sling.ai.kr} \\
}

\begin{document}
\maketitle

\begin{abstract}
Monolithic vision-language-action (VLA) models keep a multi-billion-parameter decoder inside the control loop, where batch-one DRAM bandwidth bounds the decision rate: a 3B-parameter FP16 autoregressive decoder on a 68\,GB/s edge module needs at least 353\,ms for one four-token command. Vision-Predictor-Action (VPA) and Aero-VPA remove language decoding from the loop and run a sub-20M-parameter latent predictor with a two-step flow-matching solver, but their preprints show that such a loop is neither a semantic planner nor safe without a deterministic shield. We therefore treat VPA as a subcortical-cerebellar co-processor and specify the rest of the brain around it. We contribute (i) \sysname{}, a unified eight-part cortico-cerebellar architecture with an end-to-end multi-rate dataflow, explicit tensor interfaces, a three-bus asynchronous contract, and a bandwidth-schedulability condition for the whole pipeline; (ii) a sharp-wave-ripple-inspired offline consolidation loop that distills cortex-solved recoveries into skill-gated cerebellar primitives with exact non-interference and into verified finite-state rules for the basal ganglia; (iii) a hypothalamic allostasis governor that enters energy, thermal and compute budgets into the runtime objective as barrier constraints and gives a compute-aware safe-speed bound; and (iv) remedies for VPA's open issues (multi-milestone phase resets, the mini-batch VICReg rank floor, copycat causal confusion, sim-to-real transfer) and for two integration bottlenecks (cross-frequency jitter, shield-versus-replanning arbitration). The paper reports no new robot or training experiments and closes with a pre-registered evaluation protocol.
\end{abstract}

% keywords can be removed
\keywords{Embodied AI \and brain-inspired architecture \and JEPA \and flow matching \and cerebellum \and memory consolidation \and allostasis \and runtime safety shield \and edge robotics}

\section{Introduction}
\label{sec:intro}

\paragraph{The bandwidth roofline of monolithic VLAs.}
Robot foundation models have converged on one recipe: a pre-trained vision--language backbone that emits actions either as discrete tokens \cite{brohan2023rt2,kim2024openvla} or through a continuous action head \cite{black2024pi0,bjorck2025gr00t,shukor2025smolvla}. On embedded hardware the binding constraint of this recipe is memory bandwidth, not arithmetic throughput. At batch size one, every sequential pass over a network whose weights exceed on-chip cache has to stream those weights from DRAM, so the time per decision obeys
\begin{equation}
  T_{\mathrm{dec}} \;\ge\; \frac{N \,\abs{W}\, b}{\BW},
  \label{eq:roofline}
\end{equation}
where $\abs{W}$ is the number of active parameters, $b$ the bytes per parameter, $\BW$ the sustained memory bandwidth, and $N$ the number of sequential passes per decision \cite{lee2026vpa,jiang2026vlaperf}. An autoregressive VLA that emits $q$ tokens per action dimension, for $d_a$ dimensions over a horizon of $H$ steps, has $N = qHd_a$. On a 15\,W Jetson Orin Nano (68\,GB/s, rising to 102\,GB/s in ``Super'' mode \cite{nvidia2024orinsuper}), a 3B-parameter FP16 decoder occupies 6.0\,GB, so one pass costs at least 88\,ms, a single four-token velocity command at least 353\,ms ($\le 2.8$\,Hz), and a 16-step chunk at least 5.6\,s. Flow-matching VLAs remove the factor $Hd_a$ but still stream the backbone: modeling $\pi_0$ \cite{black2024pi0} as one pass over its 3.0B vision--language backbone plus ten Euler steps of its 0.3B action expert gives 12.0\,GB per chunk in FP16 and a floor of about 176\,ms on the same module. Measurement follows the same trend. VLA-Perf \cite{jiang2026vlaperf} reports 52.6\,ms for $\pi_0$ on a Jetson Thor with one timestep of context, and 768.3\,ms once the key--value cache has grown to 13.2\,GB at 1{,}000 timesteps. Table~\ref{tab:roofline} collects these bounds.

\begin{table}[t]
 \caption{Lower bounds on decision latency from Eq.~\eqref{eq:roofline} at $\BW = 68$\,GB/s (Jetson Orin Nano, 15\,W). All rows are analytic floors that assume ideal bandwidth utilization; they are not measurements.}
  \centering
  \small
  \begin{tabular}{lrrr}
    \toprule
    Policy (weights in FP16) & Passes $N$ & Bytes per decision & Floor \\
    \midrule
    Autoregressive VLA, 3B, one 4-DoF command        & 4   & 24.0\,GB  & 353\,ms \\
    Autoregressive VLA, 3B, 16-step chunk            & 64  & 384\,GB   & 5{,}647\,ms \\
    Flow VLA, 3.0B backbone + $10\times 0.3$B expert & 11  & 12.0\,GB  & 176\,ms \\
    VPA reference configuration \cite{lee2026vpa}    & $K{+}3 = 5$ & 43.6\,MB & 0.64\,ms \\
    Aero-VPA \cite{lee2026aerovpa}                   & $K{+}3 = 5$ & 43.4\,MB & 0.64\,ms \\
    \bottomrule
  \end{tabular}
  \label{tab:roofline}
\end{table}

\paragraph{VPA as a cortical bypass.}
Vision-Predictor-Action (VPA) \cite{lee2026vpa} takes the opposite route to model compression. It moves language out of the loop: the instruction is embedded once per episode by a frozen text encoder, and a four-stage pipeline then runs on its own, namely a compact Siamese vision encoder $E_\psi$, a non-autoregressive primitive selector $\pi^h_\phi$ with a symbolic milestone pointer, a non-reconstructive JEPA latent predictor $P_\omega$ \cite{lecun2022path,assran2023ijepa} regularized by VICReg \cite{bardes2022vicreg}, and a conditional flow-matching solver $v_\theta$ \cite{lipman2023flow,liu2023rectified} that produces an $H$-step action chunk in $K$ Euler steps. Sequential depth is $D_{\mathrm{VPA}} = K+3$, independent of $H$ and $d_a$. The reference configuration has 18.3M trainable parameters and a measured network time of 10.5--14.2\,ms per decision on an Apple M4 in FP32. Aero-VPA \cite{lee2026aerovpa} specializes the design to quadrotor flight with an 18.13M-parameter RGB-D model, an ensemble-uncertainty layer, and a map-free deterministic runtime shield, and targets a 15\,W Jetson Orin Nano; its embedded latency target (99th percentile below 20\,ms) is a stated hypothesis that has not yet been tested on the module.

\paragraph{What the preprints do not deliver.}
The same two preprints also document the limits of the approach. Trained from scratch, with one goal image per task and heuristic primitive labels, VPA reaches 40.0\% success on LIBERO-10 \cite{liu2023libero} with two cameras (95\% Wilson interval 33.5--46.9\%) and 10.5\% with one, whereas pre-trained VLAs report above 90\% on the same suite, for example 94.5\% for OpenVLA-OFT \cite{kim2025oft}. In Aero-VPA's PX4 software-in-the-loop forest benchmark, behavior cloning succeeded on 0 of 60 missions because the policy copied its previous command; DAgger \cite{ross2011dagger} with a privileged supervisor reached 21.1\% and then fell to 12.8\%; and only the zero-parameter shield raised success on 180 paired missions to 52.2\% (95\% interval 45.0--59.4\%), cutting crashes from 72.2\% to 22.2\% while timeouts rose from 2.8\% to 23.3\%. Neither system has run on a physical robot. VPA is better described as a bounded-horizon, milestone-conditioned motor loop than as a small replacement for a VLA, and such a loop needs a semantic planner above it and a deterministic safety layer below it.

\paragraph{The brain as a systems blueprint.}
Mammalian brains divide the labor in the same way. Doya's taxonomy assigns unsupervised representation learning to the cerebral cortex, reward-driven reinforcement learning to the basal ganglia, and error-driven supervised learning of internal models to the cerebellum \cite{doya1999,doya2000}. The allocation of capacity, however, is inverted between biology and current robot models. The human cerebral cortex holds about 16 of the brain's 86 billion neurons (19\%) and the cerebellum about 69 billion (80\%) \cite{azevedo2009,herculano2009}; Helix places 7B parameters in its slow vision--language model and 80M (1.1\%) in its 200\,Hz visuomotor policy \cite{figure2025helix}, and a 7B planner paired with VPA would hold 99.74\% of all parameters. The inversion follows from the substrate. Neural conduction and sensor delays force biology to buy millisecond prediction with massively parallel cerebellar circuitry \cite{miall1993,wolpert1998internal}, while silicon evaluates a compact policy in a few milliseconds and instead hits Eq.~\eqref{eq:roofline} whenever a large model sits in the loop. The engineering reading is the same in both cases: keep the cerebrum large, semantic and sparsely invoked, and keep the subcortical loop compact, non-autoregressive and bound to physical time.

\paragraph{The gap.}
Industrial stacks already implement part of this picture. Helix~02 adds a 1\,kHz learned whole-body controller beneath its 200\,Hz policy and its slow planner \cite{figure2026helix02}, GR00T~N1 and $\pi_{0.5}$ separate slow semantic inference from fast action generation \cite{bjorck2025gr00t,pi2025pi05}, and GR00T~2 couples a reasoning agent to a world-action model and a whole-body controller \cite{nvidia2026gr00t2}. These systems realize three brain parts: a cortex, a cerebellum-like action generator, and a brainstem. Five functions that the brain treats as first-class remain informal or absent: (a) offline consolidation that turns episodes solved slowly by the cortex into fast subcortical skills, the role of hippocampal sharp-wave ripples \cite{mcclelland1995,buzsaki2015}; (b) predictive regulation of energy, heat and compute, the role of hypothalamic allostasis \cite{sterling2012}; (c) a specified contract between asynchronous modules that run at rates three orders of magnitude apart; (d) a rule for arbitrating between a deterministic safety layer and a replanning cortex; and (e) solutions to the failure modes that VPA and Aero-VPA document for the cerebellar loop itself.

\paragraph{Contributions.}
This paper specifies the missing parts and assembles all eight into one closed loop.
\begin{enumerate}
  \item \textbf{A unified eight-part architecture (Section~\ref{sec:arch}).} We define \sysname{}, in which cerebral cortex, basal ganglia, association tracts and corpus callosum, hippocampus, amygdala, cerebellum, diencephalon (thalamus and hypothalamus) and brainstem (with the locus coeruleus) are modules with stated tensor interfaces and operating rates. We give the end-to-end dataflow, a three-bus assume--guarantee interface contract (downward goal injection, fast continuous execution, upward interrupt escalation), and a bandwidth-schedulability condition that extends Eq.~\eqref{eq:roofline} from one model to a multi-rate pipeline (Proposition~\ref{prop:bw}).
  \item \textbf{Offline consolidation (Section~\ref{sec:swr}).} A sharp-wave-ripple-inspired pipeline replays prioritized recovery episodes, discovers candidate primitives, and installs them as skill-gated low-rank adapters that leave every existing skill bit-identical (Proposition~\ref{prop:noninterf}); the accompanying finite-state rules are checked for determinism, termination and shield non-interference before promotion.
  \item \textbf{Hypothalamic allostasis (Section~\ref{sec:allostasis}).} A governor selects power mode, solver steps, ensemble size and decision rate under forward-invariant thermal and energy constraints (Proposition~\ref{prop:thermal}) and converts the resulting decision age into a closed-form safe-speed cap (Proposition~\ref{prop:speed}).
  \item \textbf{Remedies for documented limitations and integration bottlenecks (Sections~\ref{sec:vpafix} and \ref{sec:integration}).} We give a phase-wise composition bound with an optimal milestone density (Proposition~\ref{prop:compose}), a quantitative floor for the mini-batch VICReg conflict with an unbiased estimator that removes it (Propositions~\ref{prop:vicfloor} and \ref{prop:unbiased}), an intervention-based treatment of copycat behavior, a staged sim-to-real ladder, a jitter-tolerance condition for time-indexed chunks (Proposition~\ref{prop:jitter}), and an arbitration scheme with compositional safety and bounded escalation (Propositions~\ref{prop:supremacy} and \ref{prop:ladder}).
\end{enumerate}

\paragraph{Scope.}
This is an architecture and protocol paper. It reports no new robot or training experiments. Every empirical number is quoted from the cited source. Every new quantitative statement is analytic and stated with its assumptions, and those that can be tested by computation are checked numerically in Appendix~\ref{app:verify}. Section~\ref{sec:eval} registers the hypotheses, ablations and gates by which the design can be confirmed or refuted. The anatomical vocabulary is used as a functional decomposition and a source of design constraints, not as a claim of mechanistic equivalence between brains and networks.

\section{Unified Eight-Part Cortico-Cerebellar Architecture}
\label{sec:arch}

\subsection{Anatomical commitments}
\label{sec:anatomy}

Table~\ref{tab:eight} lists the eight parts, the computational role each plays in the mammalian brain, and the module that realizes it in \sysname{}. Five anatomical facts shape the design, and each removes a simplification that is common in brain-to-AI analogies.

\emph{(R1) Association tracts are not the corpus callosum.} The callosum mainly links mirror-image regions of the two hemispheres. Binding of unlike streams is carried by long intra-hemispheric tracts and by relays through higher-order thalamic nuclei \cite{sherman2016}. In \sysname{}, cross-modal projectors take the part of association tracts, and the callosal role is reserved for synchronizing parallel, like-typed streams such as camera views.

\emph{(R2) The diencephalon routes and predicts.} Higher-order thalamic nuclei gate cortico-cortical traffic \cite{sherman2016}, and the hypothalamus regulates by anticipation (allostasis) and not only by error correction \cite{sterling2012}. Accordingly, the thalamus module is an encoder with a routing gate, and the hypothalamus module is a predictive resource governor.

\emph{(R3) Basal ganglia and cerebellum talk directly.} Disynaptic pathways connect the subthalamic nucleus to cerebellar cortex and the dentate nucleus to the striatum \cite{bostan2010pnas,bostan2018}. As in VPA, the discrete primitive token is routed straight into the latent predictor, with no cortical round trip.

\emph{(R4) The hippocampus does two jobs.} It indexes episodes quickly online, and during rest it replays them in sharp-wave ripples that drive slow consolidation elsewhere \cite{mcclelland1995,kumaran2016,buzsaki2015,girardeau2011}. Retrieval-augmented agents implement the first job only; Section~\ref{sec:swr} adds the second.

\emph{(R5) Threat handling pre-empts.} A subcortical route reaches the human amygdala within about 74\,ms of a fearful face, ahead of visual cortex \cite{mendez2016,ledoux1996,pessoa2010}; the hyperdirect cortico-subthalamic pathway implements fast global stopping \cite{nambu2002}; and the locus coeruleus--norepinephrine (LC-NE) system adapts gain between exploitation and exploration \cite{astonjones2005}. We make safety a deterministic layer on the actuation path and gate cortical invocation by surprise instead of a fixed clock.

\begin{table}[t]
 \caption{The eight parts of \sysname{}. $f_d$ is the decision rate of the fast loop (20--100\,Hz), $f_b$ the brainstem tick rate (100--1{,}000\,Hz) and $f_g$ the governor rate (1--10\,Hz).}
  \centering
  \footnotesize
  \renewcommand{\arraystretch}{1.22}
  \begin{tabularx}{\textwidth}{@{}l L{3.0cm} Y L{2.4cm} L{2.3cm}@{}}
    \toprule
    & Brain part & Module in \sysname{} (biological role in parentheses) & Symbols & Rate \\
    \midrule
    1 & Cerebral cortex & Foundation VLM/LLM planner that decomposes tasks, proposes milestones and reasons about recovery (semantics, executive planning) & $C_\Theta$ & event-driven, 0.06--10\,Hz \\
    2 & Basal ganglia & Primitive selector, milestone finite-state machine, global-stop line (action selection; chunk start/stop \cite{graybiel1998,jin2010}; hyperdirect stop) & $\pi^h_\phi$, $m_t$, $\Gamma$ & $f_d$ \\
    3 & Association tracts and corpus callosum & Goal projector and upward summary projector (cross-modal binding); view fusion and stream synchronization (homotopic coupling) & $P_\downarrow$, $P_\uparrow$, $W_{\mathrm{cc}}$ & per bus event; $f_d$ \\
    4 & Hippocampus & Online episodic store; offline replay and consolidation engine (fast indexing; ripple replay) & $\cM$ & write $\le f_d$, read on events; offline \\
    5 & Amygdala & Epistemic-uncertainty monitor and deterministic runtime shield (low-road threat pre-emption) & $\alpha(\sbar)$, $\Pi$ & $f_d$; $f_b$ \\
    6 & Cerebellum & Forward latent predictor and inverse flow-matching solver (paired internal models \cite{wolpert1998internal,wolpert1998mosaic}) & $P_\omega$, $v_\theta$ & $f_d$ \\
    7 & Diencephalon & Thalamus: sensory encoder and routing gate. Hypothalamus: allostatic governor of power, heat and compute & $E_\psi$; $\chi_t$, $\bar v_t$ & $f_d$; $f_g$ \\
    8 & Brainstem and reticular formation & Executor that interpolates, rate-limits and streams setpoints (reflex execution); LC-NE wake gate and noise gain (arousal) & $a^{\mathrm{exe}}$; $w_t$, $g_t$ & $f_b$; $f_d$ \\
    \bottomrule
  \end{tabularx}
  \label{tab:eight}
\end{table}

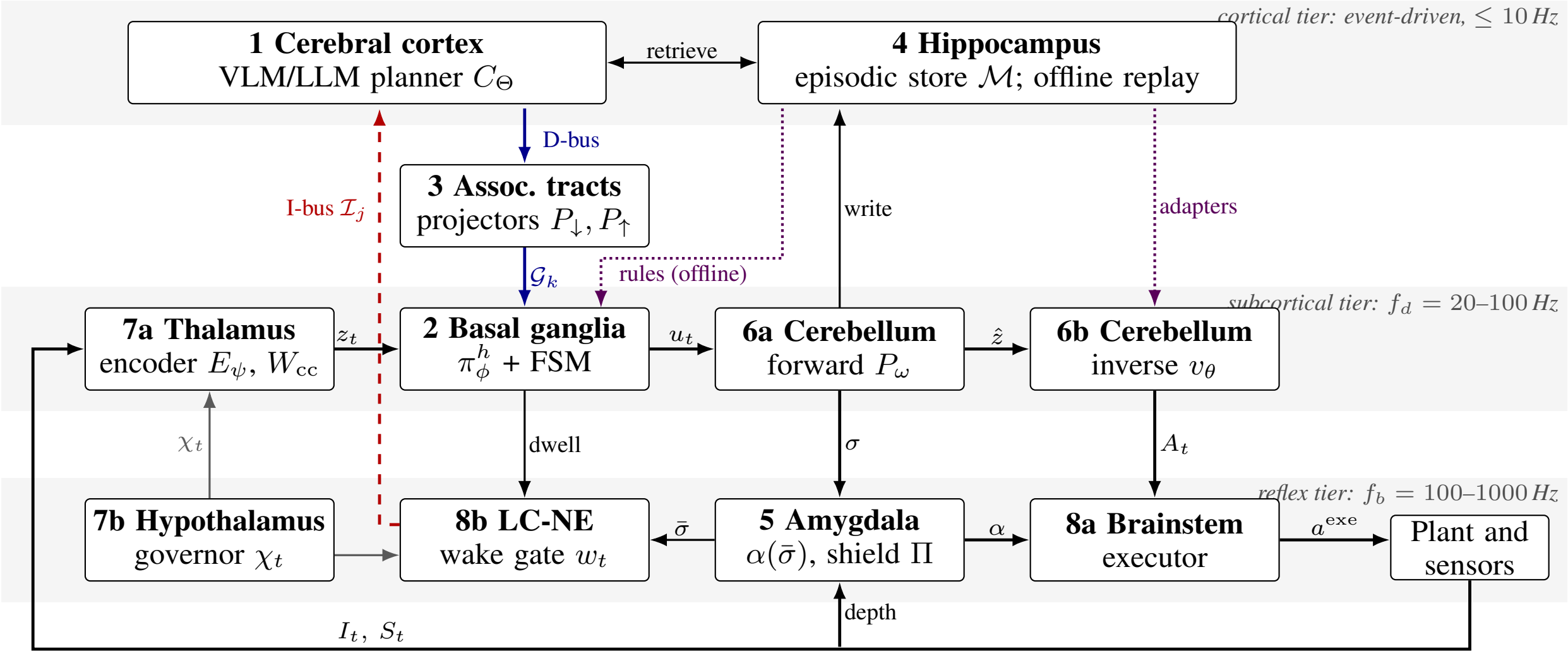
\begin{figure}[t]
  \centering
  \begin{tikzpicture}[
    font=\footnotesize, >={Latex[length=1.8mm]},
    blk/.style={draw, rounded corners=1.5pt, minimum height=8.6mm, text width=2.5cm, align=center, inner sep=1.5pt, fill=white},
    wide/.style={blk, text width=4.9cm},
    xbus/.style={->, line width=0.9pt},
    dbus/.style={->, line width=0.9pt, blue!55!black},
    ibus/.style={->, line width=0.9pt, red!70!black, dashed},
    off/.style={->, line width=0.8pt, densely dotted, violet!70!black},
    gov/.style={->, line width=0.6pt, gray!70!black},
    lab/.style={font=\scriptsize, inner sep=1pt}
  ]
  % lanes
  \fill[gray!8] (-0.88,4.35) rectangle (15.52,5.65);
  \fill[gray!8] (-0.88,1.35) rectangle (15.52,2.65);
  \fill[gray!8] (-0.88,-0.65) rectangle (15.52,0.65);
  \node[lab, anchor=north east, text=gray!60!black] at (15.47,5.62) {\textit{cortical tier: event-driven, $\le 10$\,Hz}};
  \node[lab, anchor=north east, text=gray!60!black] at (15.47,2.62) {\textit{subcortical tier: $f_d = 20$--$100$\,Hz}};
  \node[lab, anchor=north east, text=gray!60!black] at (15.47,0.63) {\textit{reflex tier: $f_b = 100$--$1000$\,Hz}};
  % cortical tier
  \node[wide] (ctx) at (2.95,5.0) {\textbf{1 Cerebral cortex}\\ VLM/LLM planner $C_\Theta$};
  \node[wide] (hpc) at (9.55,5.0) {\textbf{4 Hippocampus}\\ episodic store $\cM$; offline replay};
  % interface
  \node[blk] (asc) at (4.6,3.5) {\textbf{3 Assoc.\ tracts}\\ projectors $P_\downarrow, P_\uparrow$};
  % subcortical tier
  \node[blk] (th)  at (1.3,2.0) {\textbf{7a Thalamus}\\ encoder $E_\psi$, $W_{\mathrm{cc}}$};
  \node[blk] (bg)  at (4.6,2.0) {\textbf{2 Basal ganglia}\\ $\pi^h_\phi$ + FSM};
  \node[blk] (cbf) at (7.9,2.0) {\textbf{6a Cerebellum}\\ forward $P_\omega$};
  \node[blk] (cbi) at (11.2,2.0) {\textbf{6b Cerebellum}\\ inverse $v_\theta$};
  % reflex tier
  \node[blk] (hy)  at (1.3,0.0) {\mbox{\textbf{7b Hypothalamus}}\\ governor $\chi_t$};
  \node[blk] (lc)  at (4.6,0.0) {\textbf{8b LC-NE}\\ wake gate $w_t$};
  \node[blk] (amy) at (7.9,0.0) {\textbf{5 Amygdala}\\ $\alpha(\sbar)$, shield $\Pi$};
  \node[blk] (bs)  at (11.2,0.0) {\textbf{8a Brainstem}\\ executor};
  \node[blk, text width=1.55cm, minimum height=6.4mm] (pl) at (14.5,-0.08) {Plant and sensors};
  % X-bus
  \draw[xbus] (th) -- node[lab, above, pos=0.2] {$z_t$} (bg);
  \draw[xbus] (bg) -- node[lab, above] {$u_t$} (cbf);
  \draw[xbus] (cbf) -- node[lab, above] {$\hat z$} (cbi);
  \draw[xbus] (cbi) -- node[lab, right] {$A_t$} (bs);
  \draw[xbus] (cbf) -- node[lab, right] {$\sigma$} (amy);
  \draw[xbus] (amy) -- node[lab, above] {$\alpha$} (bs);
  \draw[xbus] (bs) -- node[lab, above] {$a^{\mathrm{exe}}$} (bs -| pl.west);
  % sensor feedback
  \draw[xbus] (pl.south) -- ++(0,-0.72) -| (-0.55,2.0) -- (th.west);
  \node[lab, anchor=south] at (3.0,-1.12) {$I_t,\ S_t$};
  \draw[xbus] (7.9,-1.12) -- node[lab, right] {depth} (amy.south);
  % D-bus
  \draw[dbus] (4.6,4.52) -- (asc.north);
  \draw[dbus] (asc) -- node[lab, right, text=blue!55!black] {$\cG_k$} (bg);
  \node[lab, text=blue!55!black, anchor=west] at (4.75,4.2) {D-bus};
  % I-bus
  \draw[ibus] ([yshift=1.6mm]lc.west) -| (3.08,4.52);
  \node[lab, text=red!70!black, anchor=east] at (3.0,3.45) {I-bus $\cI_j$};
  \draw[xbus, line width=0.6pt] (bg) -- node[lab, right] {dwell} (lc);
  \draw[xbus, line width=0.6pt] (amy) -- node[lab, above] {$\sbar$} (lc);
  % governor
  \draw[gov] ([yshift=-1.6mm]hy.east) -- ([yshift=-1.6mm]lc.west);
  \draw[gov] (hy) -- node[lab, left] {$\chi_t$} (th);
  % hippocampus
  \draw[xbus, <->, line width=0.6pt] (ctx) -- node[lab, above] {retrieve} (hpc);
  \draw[xbus, line width=0.6pt] (7.9,2.43) -- node[lab, right] {write} (7.9,4.52);
  \draw[off] (11.2,4.52) -- node[lab, right, text=violet!70!black] {adapters} (cbi.north);
  \draw[off] (7.3,4.52) |- (5.4,2.95) -- (5.4,2.43);
  \node[lab, text=violet!70!black, anchor=north west] at (5.55,2.92) {rules (offline)};
\end{tikzpicture}%
%
  \caption{\sysname{} as one closed loop. Thick black arrows carry the fast execution bus (X-bus), blue the downward goal bus (D-bus), dashed red the upward interrupt bus (I-bus), dotted violet the offline consolidation path, and gray the governor settings. The corpus-callosum role (view fusion $W_{\mathrm{cc}}$) sits inside the thalamic encoder.}
  \label{fig:arch}
\end{figure}

\subsection{Signals and tensor interfaces}
\label{sec:signals}

Table~\ref{tab:tensors} fixes the tensor interface of the fast loop for the two published instantiations. Let $t$ index decisions of the fast loop with period $T_d = 1/f_d$, let $I_t$ be the current observation (one or several camera views) and $S_t \in \R^{d_s}$ the proprioceptive state. The latent dimension is $d = 256$ throughout.

\begin{table}[t]
 \caption{Tensor interface of the fast loop. Values are taken from the VPA reference configuration and LIBERO-10 run \cite{lee2026vpa} and from Aero-VPA \cite{lee2026aerovpa}.}
  \centering
  \footnotesize
  \renewcommand{\arraystretch}{1.22}
  \begin{tabularx}{\textwidth}{@{}L{3.1cm} l Y Y@{}}
    \toprule
    Signal & Symbol & VPA & Aero-VPA \\
    \midrule
    Observation & $I_t$ & $3\times224\times224$ RGB, 196 patches (LIBERO-10 run: $128\times128$, one or two views) & $4\times128\times160$ RGB-D, 80 patches \\
    Latent state & $z_t$ & $\R^{256}$ & $\R^{256}$ \\
    Text code (once per episode) & $c_{\mathrm{text}}$ & $\R^{512}$, frozen CLIP ViT-B/32 \cite{radford2021clip} & frozen CLIP text code \\
    Goal & $\zg{1:M}$ & $\R^{M\times256}$ ($M=1$ in the reported run) & goal feature $g_t \in \R^{4}$ \\
    Primitive token & $u_t$ & $N_u = 8$ (reference); 4 heuristic labels in LIBERO-10 & $N_u = 6$, $\Embed(u_t)\in\R^{32}$ \\
    Forward prediction & $\hat z^{(1:N_e)}$ & $\R^{5\times256}$, stride $\nu = 1$ & $\R^{5\times256}$, 0.1\,s ahead \\
    Solver conditioning & $e_t$ & $\R^{d_u+2d+d_s+d_c}$ & $\R^{1073}$ \\
    Action chunk & $A_t$ & $\R^{16\times8}$ (reference), $\R^{16\times7}$ (LIBERO-10) & $\R^{16\times4}$, knot spacing $\Delta = 20$\,ms \\
    Parameters ($E_\psi$, $\pi^h_\phi$, $P_\omega$, $v_\theta$) & & $11.12+0.79+2.79+3.55 = 18.25$M & $11.17+0.67+2.72+3.57 = 18.13$M \\
    Weight traffic per decision (FP16, $K=2$) & & 43.6\,MB & 43.4\,MB \\
    \bottomrule
  \end{tabularx}
  \label{tab:tensors}
\end{table}

\subsection{End-to-end dataflow}
\label{sec:dataflow}

\paragraph{Fast loop (thalamus $\to$ basal ganglia $\to$ cerebellum $\to$ amygdala $\to$ brainstem).}
The thalamic encoder maps $B_v$ time-aligned views through a shared ViT body and fuses their class tokens with a single linear map, which is the callosal coupling of like-typed streams:
\begin{equation}
  z_t \;=\; E_\psi(I_t) \;=\; W_{\mathrm{cc}}\big[\,\mathrm{cls}(I_t^{(1)});\,\dots;\,\mathrm{cls}(I_t^{(B_v)})\,\big] \in \R^{d}.
  \label{eq:thalamus}
\end{equation}
The basal ganglia select one primitive among those that the current goal packet enables and advance the milestone pointer when a gate $\Gamma_t$ fires:
\begin{align}
  u_t &= \argmax_{u \in \cU:\ [\mathrm{mask}_k]_u = 1}\ \pi^h_\phi\big(u \mid z_t,\ \zg{m_t},\ c_{\mathrm{text}}\big),
  &
  m_{t+1} &= m_t + \ind{\Gamma_t \wedge m_t < M}.
  \label{eq:bg}
\end{align}
In VPA the gate is the latent test $\norm{z_t - \zg{m_t}}_2 < \tau^\star$ with $\tau^\star = \kappa\sqrt{2d}\,\gbar$, where $\gbar$ is the frozen running latent scale; Section~\ref{sec:milestones} strengthens it. The cerebellar forward model is an ensemble of $N_e$ heads that predicts the latent $\nu$ steps ahead from the state, the primitive and an efference copy $\abar_t$ of the last command,
\begin{align}
  \hat z^{(i)}_{t+\nu} &= z_t + P^{(i)}_\omega\big(z_t,\ \Embed(u_t),\ \abar_t\big), \qquad
  \hat z_{t+\nu} = \frac{1}{N_e}\sum_{i=1}^{N_e}\hat z^{(i)}_{t+\nu},
  \label{eq:fwd}\\
  \sigma_{t+\nu} &= \frac{1}{\sqrt{d}\,\gbar}\Big(\frac{1}{N_e}\sum_{i=1}^{N_e}\bnorm{\hat z^{(i)}_{t+\nu}-\hat z_{t+\nu}}_2^2\Big)^{1/2},
  \qquad
  \sbar_{t+\nu} = \max\!\big\{\sigma_{t+\nu},\ (1-\alpha_\sigma)\sbar_t + \alpha_\sigma\sigma_{t+\nu}\big\},
  \label{eq:sigma}
\end{align}
where the residual form with the efference copy $\abar_t$ is Aero-VPA's; the base VPA predictor takes $(z_t, u_t)$ only. The filtered dispersion $\sbar$ attacks fast and releases slowly. The cerebellar inverse model integrates a conditional flow-matching field for $K$ Euler steps from noise $\xi_t$,
\begin{equation}
\begin{aligned}
  e_t &= \Concat\big(\Embed(u_t),\, z_t,\, \hat z_{t+\nu},\, S_t,\, c_{\mathrm{text}}\big), \\
  A^{(s_{k+1})} &= A^{(s_k)} + \tfrac{1}{K}\, v_\theta\big(A^{(s_k)}, s_k \mid e_t\big),\qquad s_k = \tfrac{k}{K},\quad A^{(0)} = g_t\,\xi_t,
\end{aligned}
  \label{eq:inv}
\end{equation}
and returns the chunk $A_t = A^{(1)} \in \R^{H\times d_a}$ stamped with the capture time of $I_t$. The scalar $g_t \in (0,1]$ is the LC-NE gain (Section~\ref{sec:allostasis}); $g_t = 1$ recovers VPA. The amygdala converts dispersion into a monotone attenuation of translational speed,
\begin{equation}
  \alpha(\sbar) = \begin{cases}
    1, & \sbar \le \sigma_{\mathrm{lo}},\\[2pt]
    1 - (1-\alpha_{\min})\dfrac{\sbar-\sigma_{\mathrm{lo}}}{\sigma_{\mathrm{crit}}-\sigma_{\mathrm{lo}}}, & \sigma_{\mathrm{lo}} < \sbar < \sigma_{\mathrm{crit}},\\[6pt]
    \alpha_{\min}\ \text{and override of the primitive by brake-and-hold}, & \sbar \ge \sigma_{\mathrm{crit}},
  \end{cases}
  \label{eq:alpha}
\end{equation}
and the brainstem executes, on every tick, the shielded and attenuated time-indexed reference $r(\cdot)$ built from the latest chunks (Section~\ref{sec:jitter}):
\begin{equation}
  a^{\mathrm{exe}}(\tau) \;=\; \Pi\Big(x(\tau),\ \min\{\alpha(\sbar),\ \alpha^{\mathrm{allo}}\}\cdot r(\tau)\Big).
  \label{eq:exec}
\end{equation}
Here $x$ is the state available to the shield (odometry and depth memory), $\Pi$ is the deterministic shield map, and $\alpha^{\mathrm{allo}}$ is the hypothalamic speed cap of Section~\ref{sec:allostasis}. Only the brainstem writes to the actuators.

\paragraph{Slow loop (cortex, association tracts, hippocampus, hypothalamus, LC-NE).}
On an instruction $x_{\mathrm{lang}}$ or an interrupt $\cI_j$, the cortex reads a snapshot, retrieves episodes, and emits a goal packet:
\begin{equation}
\begin{aligned}
  \cG_k &= C_\Theta\big(x_{\mathrm{lang}},\ I_{\mathrm{snap}},\ \mathrm{Retrieve}(\cM, q_k),\ P_\uparrow(\cI_j)\big), \\
  \zg{m} &= \begin{cases} E_\psi\big(I_g^{(m)}\big) & \text{if a goal image is retrieved or generated},\\ P_\downarrow\big(h^{(m)}, z_{\mathrm{snap}}\big) & \text{if the goal is projected from the cortical state } h^{(m)}. \end{cases}
\end{aligned}
  \label{eq:cortex}
\end{equation}
The association-tract projectors $P_\downarrow$ and $P_\uparrow$ are the only learned components that touch both representation spaces. The hippocampus appends a record $(z_t, S_t, u_t, a^{\mathrm{exe}}_t, \sbar_t, \mathrm{flags}_t)$ to $\cM$ whenever the thalamic routing gate marks the step as salient (interrupts, shield activity, milestone transitions) and otherwise at a low reservoir rate; storing latents instead of frames costs $2d$ bytes per step in FP16, or 92\,MB per hour at 50\,Hz. The hypothalamus updates a configuration $\chi_t$ and a speed cap at rate $f_g$, and the LC-NE gate raises an interrupt when a surprise score crosses a threshold; both are defined in Section~\ref{sec:allostasis}.

\subsection{Multi-rate timing and bandwidth schedulability}
\label{sec:timing}

The brainstem tick $\delta_b = 1/f_b$ is the base clock. The decision period is an integer multiple $T_d = n_d\delta_b$ and the governor period an integer multiple $T_g = n_gT_d$, so that fast cycles nest inside slow ones, as in theta--gamma coupling \cite{lisman2013}. The cortex is asynchronous, with a response time $T_C$ that ranges from about 0.1\,s to tens of seconds. All messages carry capture timestamps from one monotonic clock.

Equation~\eqref{eq:roofline} bounds one model. When several modules share one memory system, their weight traffic adds.

\begin{proposition}[Bandwidth schedulability]
\label{prop:bw}
Let modules $j \in J$ run on a device with sustained memory bandwidth $\BW$. Suppose one invocation of module $j$ makes $N_j$ sequential passes over $\abs{W_j}$ parameters of $b_j$ bytes that do not fit in on-chip cache, and that module $j$ is invoked at mean rate $f_j$. Write $B_j = N_j\abs{W_j}b_j$. Then (i) each invocation takes at least $B_j/\BW$, and (ii) the rates can be sustained only if
\begin{equation}
  \sum_{j\in J} f_j\,B_j \;\le\; \BW .
  \label{eq:bwsched}
\end{equation}
In particular, a co-located cortex $c$ can make at most $\big(\BW - \sum_{j\ne c} f_jB_j\big)/(\abs{W_c}b_c)$ weight passes per second.
\end{proposition}
\begin{proof}
A pass over weights that are not cached transfers $\abs{W_j}b_j$ bytes from DRAM, and at most $\BW$ bytes move per second, which gives (i). Over an interval of length $T$ the device moves at most $\BW\,T$ bytes while the modules require $\sum_j f_jTB_j$, which gives (ii); the last claim solves \eqref{eq:bwsched} for $f_cN_c$.
\end{proof}

Condition~\eqref{eq:bwsched} is necessary but not sufficient, since it ignores arithmetic, activations and scheduling. It is still informative. In FP16 the reference fast loop streams 43.6\,MB per decision, hence 2.18\,GB/s at $f_d = 50$\,Hz, which is 3.2\% of a 68\,GB/s module. A co-located 3B-parameter FP16 planner could then make at most 10.97 passes per second on that module (16.6 in Super mode), and a 7B-parameter FP16 planner at most 19.1 on a Jetson Thor at the 270\,GB/s that VLA-Perf assumes \cite{jiang2026vlaperf}. The fast loop is cheap to protect: the governor enforces \eqref{eq:bwsched} by capping the cortical token rate instead of slowing the loop.

\subsection{Asynchronous interface contract}
\label{sec:contract}

The three buses of Fig.~\ref{fig:arch} are specified as assume--guarantee contracts in Table~\ref{tab:contract}. The goal packet and the interrupt packet are
\begin{align}
  \cG_k &= \big\langle k,\ \mathrm{ack},\ t_{\mathrm{snap}},\ z_{\mathrm{snap}},\ c_{\mathrm{text}},\ \zg{1:M},\ \Gamma^{(1:M)},\ \mathrm{mask}_k \in \{0,1\}^{N_u},\ T_{\mathrm{dw}}^{(1:M)},\ \xi_\Pi \in \Xi,\ \mathcal{B},\ \mathrm{TTL}\big\rangle,
  \label{eq:goalpacket}\\
  \cI_j &= \big\langle j,\ \mathrm{cause} \in \cC,\ t,\ z_t,\ m_t,\ \sbar_{t-L:t},\ b_t,\ \mathrm{keyframes},\ (E_t,\Theta_t)\big\rangle ,
  \label{eq:interrupt}
\end{align}
where $\Gamma^{(m)}$ are symbolic preconditions, $T_{\mathrm{dw}}^{(m)}$ dwell timeouts, $\xi_\Pi$ the index of a pre-verified shield parameter set, $\mathcal{B}$ the allostatic envelope, $b_t$ a compact summary of the shield's active constraints, and $(E_t,\Theta_t)$ the energy and thermal state. The cause set is
$\cC = \{\textsc{Uncertainty}, \textsc{Dwell}, \textsc{Blocked}, \textsc{Novel}, \textsc{Budget}, \textsc{Link}\}$: sustained $\sbar \ge \sigma_{\mathrm{crit}}$, a milestone dwell timeout, exhaustion of shield-local recovery, an observation or request outside the support of $E_\psi$ or of $\cU$, an infeasible resource envelope, and a lost or expired cortical link. Every interrupt increments the epoch $j$, and a goal packet is accepted only if its $\mathrm{ack}$ equals the current epoch (Section~\ref{sec:arbitration}).

\begin{table}[t]
 \caption{Interface contract. Each bus lists what the sender must ensure and what the receiver guarantees in return.}
  \centering
  \footnotesize
  \renewcommand{\arraystretch}{1.22}
  \begin{tabularx}{\textwidth}{@{}L{2.2cm} L{2.6cm} Y Y@{}}
    \toprule
    Bus and rate & Payload & Sender ensures & Receiver guarantees \\
    \midrule
    D-bus, cortex $\to$ subcortex, event-driven (0.1--5\,Hz) & $\cG_k$, Eq.~\eqref{eq:goalpacket} & Well-typed packet; monotone $k$; $\mathrm{ack}$ of the interrupt it answers; milestones inside the latent support; a reply or keep-alive within $T_C^{\max}$ & Validation of epoch, TTL, staleness, admissibility and shield feasibility; atomic swap at a chunk boundary; ACK or NACK within $T_d$; the fast loop never blocks on the cortex \\
    X-bus, thalamus $\to$ brainstem, $f_d$ (20--100\,Hz) & $\langle t_{\mathrm{cap}}, u_t, A_t,$ $\sbar_{t+\nu}, H_t\rangle$ & Chunk age at most $\ell_{\max}$ (99th percentile); consecutive chunks agree within $\varepsilon_c$ on their overlap & Capture-time-indexed playback; tolerance of $n_{\mathrm{miss}}$ missed decisions (Proposition~\ref{prop:jitter}); hold on expiry; shield on every tick \\
    I-bus, subcortex $\to$ cortex and hippocampus, interrupt-driven & $\cI_j$, Eq.~\eqref{eq:interrupt} & Raised only for causes in $\cC$; refractory period $T_{\mathrm{ref}}$; the subcortex holds a safe primitive until the interrupt is resolved or escalated & A goal packet with $\mathrm{ack}=j$ that takes $b_t$ into account, or an explicit hand-off to the terminal safe behavior \\
    \bottomrule
  \end{tabularx}
  \label{tab:contract}
\end{table}

\subsection{Online loop}
\label{sec:online}

Algorithm~\ref{alg:online} gives one brainstem tick. The cortex and the offline consolidation engine do not appear in it: the former communicates only through the D- and I-buses, and the latter runs while the platform is idle.

\begin{algorithm}[t]
\caption{\sysname{} online loop: one brainstem tick $n$ (the cortex runs asynchronously)}
\label{alg:online}
\begin{algorithmic}[1]
\REQUIRE goal packet $\cG_k$; frozen $E_\psi, P_\omega$; $\pi^h_\phi$, $v_\theta$; shield $\Pi$; configuration $\chi$; epoch $j$; pointer $m$
\STATE $r \leftarrow \textsc{TimeIndex}(A_{\mathrm{cur}}, A_{\mathrm{prev}}, \mathrm{now})$ \COMMENT{brainstem: capture-time indexing, cross-fade (Eq.~\ref{eq:blend})}
\IF{no valid chunk covers $\mathrm{now}$}
  \STATE $r \leftarrow 0$ \COMMENT{hold}
\ENDIF
\STATE $a^{\mathrm{exe}} \leftarrow \Pi\big(x,\ \min\{\alpha(\sbar), \alpha^{\mathrm{allo}}\}\cdot r\big)$; send $a^{\mathrm{exe}}$ \COMMENT{amygdala low road, every tick}
\IF{$n \bmod n_d = 0$ \AND a new frame $I$ is available}
  \STATE $z \leftarrow E_\psi(I)$ \COMMENT{thalamus, Eq.~\ref{eq:thalamus}}
  \IF{$\Gamma$ holds for $n_{\mathrm{dw}}$ consecutive decisions \AND $m < M$}
    \STATE $m \leftarrow m+1$ \COMMENT{basal ganglia: gated advance (Eq.~\ref{eq:gate})}
  \ENDIF
  \STATE $u \leftarrow \argmax_{u:\,[\mathrm{mask}_k]_u=1}\pi^h_\phi(u \mid z, \zg{m}, c_{\mathrm{text}})$ \COMMENT{Eq.~\ref{eq:bg}}
  \STATE $(\hat z, \sigma) \leftarrow P_\omega(z, u, \abar)$; update $\sbar$ \COMMENT{cerebellum, forward (Eqs.~\ref{eq:fwd}--\ref{eq:sigma})}
  \STATE $A \leftarrow \textsc{Euler}_K(v_\theta;\ g\,\xi,\ e)$; publish $\langle t_{\mathrm{cap}}, u, A, \sbar\rangle$ \COMMENT{cerebellum, inverse (Eq.~\ref{eq:inv})}
  \STATE \textbf{if} the routing gate marks the step salient \textbf{then} append the record to $\cM$ \COMMENT{hippocampus}
  \STATE $s^{\mathrm{LC}} \leftarrow$ surprise score (Eq.~\ref{eq:lc})
  \IF{a cause in $\cC$ is active \AND the refractory period has elapsed}
    \STATE $j \leftarrow j+1$; raise $\cI_j$; enter the escalation ladder of Section~\ref{sec:arbitration} \COMMENT{LC-NE}
  \ENDIF
\ENDIF
\IF{$n \bmod (n_d n_g) = 0$}
  \STATE $(\chi, \alpha^{\mathrm{allo}}, \theta_w) \leftarrow \textsc{Governor}(E, \Theta, \text{latency statistics}, \cG_k)$ \COMMENT{hypothalamus (Eq.~\ref{eq:gov})}
\ENDIF
\IF{a packet $\cG'$ is pending \AND a chunk boundary has been reached}
  \IF{$\mathrm{ack}(\cG') = j$ \AND TTL, staleness, admissibility and shield feasibility hold}
    \STATE $\cG_k \leftarrow \cG'$; $m \leftarrow 1$; send ACK
  \ELSE
    \STATE send NACK; keep the current behavior
  \ENDIF
\ENDIF
\end{algorithmic}
\end{algorithm}

\section{Architectural Extensions and Gap Resolution}
\label{sec:ext}

Each subsection below takes one gap, states the mechanism that closes it, and gives either a formal statement with its assumptions or a hypothesis that Section~\ref{sec:eval} tests. Table~\ref{tab:gaps} gives the map.

\begin{table}[t]
 \caption{Gaps, mechanisms, and where each is stated and tested. Formal statements are conditional on the assumptions given with them.}
  \centering
  \footnotesize
  \renewcommand{\arraystretch}{1.22}
  \begin{tabularx}{\textwidth}{@{}L{2.7cm} Y L{3.3cm} L{1.5cm}@{}}
    \toprule
    Gap & Mechanism & Statement & Test \\
    \midrule
    Offline consolidation & Prioritized latent replay; novelty-based primitive discovery; skill-gated adapters; verified rules; promotion gate & Prop.~\ref{prop:noninterf} (exact non-interference) & H\ref{hyp:swr} \\
    Allostasis & Barrier-constrained governor; predictive energy price; compute-aware speed cap; priced LC-NE wake gate & Props.~\ref{prop:thermal}, \ref{prop:speed} & H\ref{hyp:allo} \\
    Phase resets, $M>1$ & Conjunctive debounced gate; conformal thresholds; bi-Lipschitz shaping; dwell escalation & Lemma~\ref{lem:conformal}; Prop.~\ref{prop:compose}; Cor.~\ref{cor:density} & H\ref{hyp:ms} \\
    VICReg rank conflict & Split-batch estimator; feature queue; grouped decorrelation & Props.~\ref{prop:vicfloor}, \ref{prop:unbiased} & H\ref{hyp:vic} \\
    Copycat confusion & Efference-copy routing; innovation targets; interventional aggregation; latent supervision; feedback-error learning & Hypotheses only (earlier remedies failed) & H\ref{hyp:copy} \\
    Sim-to-real & Frozen distilled encoder; identified delay model; conformal recalibration; label-free adaptation & Staged gates (Table~\ref{tab:ladder}) & Sec.~\ref{sec:ladder} \\
    Cross-frequency jitter & Capture-time indexing; partitioned scheduling; nested clocks; staleness test & Props.~\ref{prop:bw}, \ref{prop:jitter} & H\ref{hyp:lat} \\
    Shield versus replanning & Single writer; asymmetric commands; shield-aware replanning; epoch fencing; escalation ladder & Props.~\ref{prop:supremacy}, \ref{prop:ladder} & H\ref{hyp:arb} \\
    \bottomrule
  \end{tabularx}
  \label{tab:gaps}
\end{table}

\subsection{Offline consolidation: a sharp-wave-ripple-inspired loop}
\label{sec:swr}

\paragraph{Problem.}
When the fast loop cannot proceed, an interrupt wakes the cortex, which resolves the situation slowly: it re-sequences existing primitives through new milestones, or it issues low-rate commands that the brainstem executes under the shield. In current hierarchical agents the episode is then stored at best as text or vectors, and the next occurrence of the same anomaly costs the same seconds of cortical deliberation. Complementary-learning-systems theory describes the missing step: fast hippocampal traces are replayed offline and gradually train the slow learner \cite{mcclelland1995,kumaran2016}, with replay concentrated in sharp-wave ripples during rest \cite{buzsaki2015,girardeau2011}. In \sysname{} the roles are transposed. The slow, capable system is the cortex, and the system to be trained is the compact subcortical loop, which is where latency matters.

\paragraph{Tagging while awake.}
An episode record is $\epsilon_i = \big(\cG^{(i)}, \{(z_t, S_t, u_t, a^{\mathrm{exe}}_t, \sbar_t, \mathrm{flags}_t)\}_{t=1}^{L_i}, \{\cI_j\}, \kappa_i, o_i\big)$, where $\kappa_i$ is the cortical trace (milestones issued, direct commands, and a candidate rule in the language defined below) and $o_i \in \{0,1\}$ records whether the recovery ended with a milestone advance and a quiet shield. Each record receives a salience
\begin{equation}
  s_i = w_\sigma \max_t \frac{\sbar_t}{\sigma_{\mathrm{crit}}} + w_c\,\ind{\text{cortical recovery in }\epsilon_i} + w_\Pi\,\frac{\#\{t: \text{shield active}\}}{L_i} + w_\nu\,\nu_i ,
  \label{eq:salience}
\end{equation}
with $\nu_i$ the novelty of Eq.~\eqref{eq:novelty}. Accumulated salience since the last consolidation acts as sleep pressure: the hypothalamic governor schedules a consolidation phase when the pressure exceeds a threshold and the platform is docked, charging or idle with thermal headroom.

\paragraph{Ripple selection and replay.}
Offline, records are drawn from the prioritized distribution \cite{schaul2016per}
\begin{equation}
  q(i) = \frac{\exp(\eta\,s_i - \lambda_a\,\mathrm{age}_i)}{\sum_{i'}\exp(\eta\,s_{i'} - \lambda_a\,\mathrm{age}_{i'})} ,
  \label{eq:priority}
\end{equation}
and replayed in latent space at a temporal stride $c \ge 1$. Because $\cM$ stores encoder outputs, replay never runs $E_\psi$ and never touches raw frames. Successful recoveries ($o_i = 1$) are positive exemplars for distillation; failed ones contribute only negative examples to rule guards.

\paragraph{Segmentation and novelty.}
Replayed trajectories are cut at start/stop boundaries, the analogue of striatal chunk bracketing \cite{graybiel1998,jin2010}. A boundary is placed where the normalized forward surprise $\delta_t = \norm{z_{t+\nu} - \hat z_{t+\nu}}_2 / (\sqrt{d}\,\gbar)$ exceeds a calibrated quantile, where a proprioceptive event occurs (gripper, contact), or where the cortex switched sub-goal. A segment $c$ is novel if no existing primitive explains its actions:
\begin{equation}
  \nu(c) = \min_{u \in \cU}\ \frac{1}{\abs{c}}\sum_{t \in c}\Exp_{\xi,s}\bnorm{v_\theta\big(A_t^{(s)}, s \mid e_t(u)\big) - (A_t - \xi)}_2^2 \;-\; \bar\ell_u \;>\; \varepsilon_{\mathrm{nov}},
  \label{eq:novelty}
\end{equation}
where $A_t^{(s)} = sA_t + (1-s)\xi$ is the flow-matching interpolant, $e_t(u)$ the conditioning with primitive $u$ substituted, and $\bar\ell_u$ the validation loss of $u$ on routine data. Novel segments are clustered in the space of latent displacement and action chunk, and a cluster with at least $n_{\min}$ members becomes a candidate primitive $k$. Segments that are not novel need no new skill: the cortical contribution was a new ordering of known primitives, and only a rule is consolidated.

\paragraph{Cerebellar installation by skill-gated adapters.}
VPA freezes $E_\psi$ and $P_\omega$ after the first training stage so that the solver sees a stationary conditioning manifold, and a consolidation step must not undo that. The capacity added during consolidation is active only for the new primitive. For every adapted linear layer $\ell$ of $P_\omega$ and $v_\theta$ with weight $W_\ell \in \R^{p_\ell\times q_\ell}$,
\begin{equation}
  W_\ell(u) \;=\; W_\ell \;+\; \sum_{k \in \cU_{\mathrm{new}}} \ind{u = k}\ \mathbf{B}^{(k)}_\ell \mathbf{D}^{(k)}_\ell,
  \qquad \mathbf{B}^{(k)}_\ell \in \R^{p_\ell\times r},\ \ \mathbf{D}^{(k)}_\ell \in \R^{r\times q_\ell},
  \label{eq:adapter}
\end{equation}
a low-rank update \cite{hu2022lora} gated by the discrete token that the basal ganglia already emit. The embedding table gains one row, the selector gains one output logit, and all base weights, old embedding rows and old logits stay frozen. This is the modular structure of MOSAIC, in which paired forward and inverse models are selected by a responsibility signal \cite{wolpert1998mosaic}, with the selector in the role of the responsibility estimator. The adapters, the new embedding and the new logit minimize
\begin{equation}
  \mathcal{L}_{\mathrm{cons}}(k) =
  \underbrace{\Exp\bnorm{v_{\theta'}\big(A_t^{(s)}, s \mid e_t\big) - (A_t - \xi)}_2^2}_{\text{inverse model on replay of } k}
  + \lambda_P\underbrace{\Exp\bnorm{\hat z'_{t+\nu} - \sg(z_{t+\nu})}_2^2}_{\text{forward model on replay of } k}
  + \lambda_h\underbrace{\big(\mathrm{CE}_{k} + \mathrm{CE}_{\mathrm{reh}}\big)}_{\text{new selector logit}},
  \label{eq:cons}
\end{equation}
where $\mathrm{CE}_k$ labels replayed steps of the new skill with $k$, and $\mathrm{CE}_{\mathrm{reh}}$ labels rehearsed routine latents with the old selector's own decisions, as in learning without forgetting \cite{li2017lwf}.

\begin{proposition}[Non-interference of skill-gated consolidation]
\label{prop:noninterf}
Let primed symbols denote the models after installing primitive $k \notin \cU$ by Eq.~\eqref{eq:adapter} with frozen base weights, frozen old embedding rows and frozen old logits. Then for every $u \in \cU$ and all inputs, $P_{\omega'}(z,u,\abar) = P_\omega(z,u,\abar)$ and $v_{\theta'}(\cdot,\cdot \mid e(u)) = v_\theta(\cdot,\cdot \mid e(u))$, so that for any noise $\xi$ the $K$-step chunk is unchanged. The selected primitive differs from the pre-consolidation choice only on the recruitment set $\mathcal{R}_k = \{(z, z_g, c): \mathrm{logit}_k > \max_{u\in\cU}\mathrm{logit}_u\}$.
\end{proposition}
\begin{proof}
For $u \in \cU$ the indicator in \eqref{eq:adapter} vanishes, so every layer of $P_{\omega'}$ and $v_{\theta'}$ applies the frozen $W_\ell$ to inputs built from frozen embedding rows; the conditioning $e_t$ depends on the models only through $\hat z_{t+\nu}$, which is unchanged, and the Euler map is a composition of unchanged evaluations. The old logits are frozen, so the $\argmax$ over $\cU \cup \{k\}$ can change only where the new logit is the largest.
\end{proof}

Proposition~\ref{prop:noninterf} converts catastrophic forgetting from a property to be measured across all skills into one scalar to be controlled: the probability of $\mathcal{R}_k$ on routine data, the false-recruitment rate. The price is linear growth in stored parameters. With rank $r=8$ on the attention and MLP matrices of a four-block, width-256 solver (assuming a $4\times$ MLP expansion) and on the three layers of each predictor head, one primitive adds about 0.25M parameters (1.4\% of Aero-VPA's 18.13M). Per-decision weight traffic grows by less than 2\%, because only the selected primitive's adapter is read. Sharp-Wave Ripples Learning \cite{sun2026swrl} reaches a similar goal differently: it regenerates activations from stored statistics and meta-learns how to fuse a fast learner into a stable one without exemplars. We store compact latents and isolate plasticity by construction, which suits a model that is small and safety-relevant.

\paragraph{Basal-ganglia rule synthesis.}
The cortex also proposes, in a restricted rule language, how the anomaly should be handled next time without it:
\begin{equation}
  \textsc{when}\ \ \mathrm{cause} = c \ \wedge\ \varphi_{\mathrm{pre}}(S, m, b)\ \ \textsc{do}\ \ \big\langle (u_1, z_g^{1}, \Gamma^{1}, T^{1}), \dots, (u_n, z_g^{n}, \Gamma^{n}, T^{n})\big\rangle\ \ \textsc{then resume, else escalate}.
  \label{eq:rule}
\end{equation}
Guards $\varphi_{\mathrm{pre}}$ are Boolean combinations of linear inequalities over proprioceptive features, the pointer and the shield summary, so that their satisfiability is decidable by an SMT solver \cite{demoura2008z3}. A rule is admitted only if five checks pass: (V1) it is well-typed and refers only to installed primitives; (V2) its guard is disjoint from, or strictly ordered by priority against, every existing guard for the same cause, which keeps the machine deterministic; (V3) its body is finite, each step has a finite dwell timeout, and it cannot re-enter itself more than a fixed depth, which gives termination; (V4) it selects shield parameters only inside the pre-verified set $\Xi$; and (V5) on replay its guard fires on the tagged episodes and stays silent on rehearsal episodes at stated recall and precision.

\paragraph{Promotion.}
A candidate primitive and its rule run first in shadow mode (computed, logged, not executed), then on a canary fraction of simulated missions, and are committed to a versioned registry only if (a) a regression suite shows non-inferior success on existing skills, i.e.\ the one-sided confidence bound on the difference exceeds $-\delta_{\mathrm{NI}}$; (b) the false-recruitment rate and the shield-intervention rate do not increase; and (c) on held-out instances of the anomaly class, the cortical wake rate falls. The cortex is told the new vocabulary through $\mathrm{mask}_k$ and a text description stored in $\cM$. Algorithm~\ref{alg:swr} summarizes the loop.

\begin{algorithm}[t]
\caption{Sharp-wave-ripple-inspired offline consolidation}
\label{alg:swr}
\begin{algorithmic}[1]
\REQUIRE episodic store $\cM$ with saliences $s_i$; models $(P_\omega, v_\theta, \pi^h_\phi)$; rule set $\mathcal{F}$; regression suite $\mathcal{S}$
\ENSURE updated registry of primitives and rules, or no change
\STATE draw a replay batch $\{\epsilon_i\} \sim q$ (Eq.~\ref{eq:priority}); cut each trajectory at start/stop boundaries
\STATE compute $\nu(c)$ for every segment (Eq.~\ref{eq:novelty}); cluster novel segments; keep clusters with $\ge n_{\min}$ members
\FOR{each candidate primitive $k$}
  \STATE add adapters, embedding row and logit (Eq.~\ref{eq:adapter}); minimize $\mathcal{L}_{\mathrm{cons}}(k)$ with rehearsal (Eq.~\ref{eq:cons})
\ENDFOR
\FOR{each successful cortical recovery with a candidate rule $\varrho$ (Eq.~\ref{eq:rule})}
  \IF{checks V1--V5 pass against $\mathcal{F}$}
    \STATE add $\varrho$ to the candidate set
  \ENDIF
\ENDFOR
\STATE evaluate candidates in shadow mode, then on a canary fraction of $\mathcal{S}$
\IF{non-inferiority, false-recruitment, shield-intervention and wake-rate criteria all hold}
  \STATE commit a new registry version; update $\mathrm{mask}$ and the skill descriptions in $\cM$
\ELSE
  \STATE discard the candidates; keep the episodes for the next cycle
\ENDIF
\end{algorithmic}
\end{algorithm}

\subsection{Hypothalamic allostasis: energy, heat and compute in the control objective}
\label{sec:allostasis}

\paragraph{Problem.}
Edge deployments expose discrete power modes (7, 15 and 25\,W on a Jetson Orin Nano \cite{nvidia2024orinsuper}) and are limited by battery energy and junction temperature. Today these are handled by reactive throttling outside the policy. Throttling changes the decision latency, the decision latency changes the safe speed, and the policy is never told. Allostasis \cite{sterling2012} is the alternative: forecast demand and move the operating point before an error develops.

\paragraph{Resource model.}
The governor acts every $T_g$ on a configuration $\chi = (p, K, n_e, f_d)$ from a finite set $\mathcal{X}$: power mode, Euler steps, active ensemble heads and decision rate. Let $E_t$ be the remaining energy, $\Theta_t$ the junction temperature, $w_t \in \{0,1\}$ the cortical wake state, and $P^h_t = P_{\mathrm{cmp}}(\chi_t) + w_tP_{\mathrm{ctx}}$ the heat dissipated by onboard computation. With a first-order thermal model,
\begin{align}
  E_{t+1} &= E_t - T_g\big[P_{\mathrm{act}}(\bar v_t) + P^h_t\big], \label{eq:energy}\\
  \Theta_{t+1} &= \Theta_t + \frac{T_g}{C_{\mathrm{th}}}\Big[P^h_t - \frac{\Theta_t - \Theta_{\mathrm{amb}}}{R_{\mathrm{th}}}\Big], \label{eq:thermal}
\end{align}
where $\bar v_t$ is the commanded speed cap and $P_{\mathrm{act}}$ the actuation power. Decision latency follows the roofline form used by VLA-Perf \cite{jiang2026vlaperf}, the larger of memory time and compute time:
\begin{equation}
  \ell(\chi) = \max\!\Big\{\frac{b\,\big(\abs{W_E} + \abs{W_\pi} + \tfrac{n_e}{N_e}\abs{W_P} + K\abs{W_v}\big)}{\BW(p)},\ \ell_{\mathrm{flop}}(\chi)\Big\} + \ell_0 ,
  \label{eq:latmodel}
\end{equation}
and the decision age $T_{\mathrm{age}}(\chi) \ge \ell(\chi)$, the delay from image capture to the first setpoint that the image influences, is profiled per configuration.

\paragraph{Thermal and energy barriers.}
Temperature is kept below $\Theta_{\max}$ by a discrete-time control barrier condition \cite{agrawal2017dcbf,ames2019cbf} on $h_t = \Theta_{\max} - \Theta_t$, which caps the admissible heat:
\begin{equation}
  P^h_t \;\le\; P^{\mathrm{th}}_{\max}(\Theta_t) := \frac{\Theta_t - \Theta_{\mathrm{amb}}}{R_{\mathrm{th}}} + \gamma_\Theta\,\frac{C_{\mathrm{th}}}{T_g}\,(\Theta_{\max} - \Theta_t), \qquad \gamma_\Theta \in (0,1].
  \label{eq:thermalcap}
\end{equation}

\begin{proposition}[Thermal forward invariance]
\label{prop:thermal}
Assume the model \eqref{eq:thermal} with $T_g \le R_{\mathrm{th}}C_{\mathrm{th}}$, a lowest-power configuration with heat $P_{\min} \le (\Theta_{\max} - \Theta_{\mathrm{amb}})/R_{\mathrm{th}}$, and $\gamma_\Theta \in [T_g/(R_{\mathrm{th}}C_{\mathrm{th}}), 1]$. If $\Theta_{\mathrm{amb}} \le \Theta_0 \le \Theta_{\max}$ and the governor always selects a configuration satisfying \eqref{eq:thermalcap}, then such a configuration exists at every step and $\Theta_{\mathrm{amb}} \le \Theta_t \le \Theta_{\max}$ for all $t$; moreover $\Theta_{\max} - \Theta_t \ge (1-\gamma_\Theta)^t(\Theta_{\max} - \Theta_0)$.
\end{proposition}
\begin{proof}
Substituting \eqref{eq:thermalcap} into \eqref{eq:thermal} gives $h_{t+1} = h_t - \tfrac{T_g}{C_{\mathrm{th}}}\big[P^h_t - \tfrac{\Theta_t-\Theta_{\mathrm{amb}}}{R_{\mathrm{th}}}\big] \ge (1-\gamma_\Theta)h_t \ge 0$. Since $P^h_t \ge 0$, $\Theta_{t+1} - \Theta_{\mathrm{amb}} \ge \big(1 - \tfrac{T_g}{R_{\mathrm{th}}C_{\mathrm{th}}}\big)(\Theta_t - \Theta_{\mathrm{amb}}) \ge 0$. The cap $P^{\mathrm{th}}_{\max}$ is affine in $\Theta_t$, so on $[\Theta_{\mathrm{amb}}, \Theta_{\max}]$ it is at least $\min\{\gamma_\Theta C_{\mathrm{th}}/T_g,\ 1/R_{\mathrm{th}}\}(\Theta_{\max}-\Theta_{\mathrm{amb}}) = (\Theta_{\max}-\Theta_{\mathrm{amb}})/R_{\mathrm{th}} \ge P_{\min}$, so the lowest-power configuration is always admissible.
\end{proof}

The energy analogue requires that the energy left after the next governor period stays above a reserve, $E_{t+1} \ge E_{\mathrm{res}}(x_t)$ with $E_{t+1}$ from \eqref{eq:energy}, where $E_{\mathrm{res}}$ is the energy needed to reach a safe terminal state from $x_t$ (return, land or park) with margin. Model error is absorbed by tightening $\Theta_{\max}$ and $E_{\mathrm{res}}$ by the identified one-step error.

\paragraph{Compute-aware safe speed.}
A lower power mode lengthens the decision age, and the vehicle travels blind for longer. Aero-VPA identifies a dead time of 0.24\,s and a first-order lag of 0.5\,s in its simulated vehicle and notes that the reaction time assumed by its evaluated braking envelope (at most 0.53\,s) does not cover them \cite{lee2026aerovpa}. The next statement makes the reaction time explicit and ties it to the configuration.

\begin{proposition}[Compute-aware safe speed]
\label{prop:speed}
Consider motion along a line at speed $v_0$ towards a static obstacle that becomes observable at range $d$. Let the commanded speed pass through a dead time $T_{\mathrm{dead}}$ and a first-order lag with time constant $T_{\mathrm{lag}}$, let braking commands start $T_{\mathrm{age}}(\chi)$ after the obstacle becomes observable, and let the commanded braking profile decrease monotonically from $v_0$ to zero with commanded stopping distance $c_b v_0^2/a_{\max}$. Then the distance traveled before rest is exactly
\begin{equation}
  D_{\mathrm{stop}}(v_0, \chi) = v_0\,T_r(\chi) + \frac{c_b\,v_0^2}{a_{\max}}, \qquad T_r(\chi) = T_{\mathrm{age}}(\chi) + T_{\mathrm{dead}} + T_{\mathrm{lag}},
  \label{eq:dstop}
\end{equation}
and the vehicle stops at least $d_m$ short of the obstacle if and only if
\begin{equation}
  v_0 \;\le\; v_{\max}(\chi, d) = \frac{a_{\max}}{2c_b}\Big[-T_r(\chi) + \sqrt{T_r(\chi)^2 + \frac{4c_b\,(d - d_m)}{a_{\max}}}\,\Big].
  \label{eq:vmax}
\end{equation}
\end{proposition}
\begin{proof}
Let $u(\cdot)$ be the commanded speed and $v(\cdot)$ the actual speed, with $T_{\mathrm{lag}}\dot v(t) = u(t - T_{\mathrm{dead}}) - v(t)$. Until $T_{\mathrm{age}} + T_{\mathrm{dead}}$ the plant sees $u = v_0$ and travels $v_0(T_{\mathrm{age}} + T_{\mathrm{dead}})$. Afterwards, integrating the lag equation from the start of braking to rest gives $\int v = \int u + T_{\mathrm{lag}}\big(v_0 - v(\infty)\big) = c_bv_0^2/a_{\max} + T_{\mathrm{lag}}v_0$, and $v \ge 0$ throughout because $u \ge 0$. Summing gives \eqref{eq:dstop}; \eqref{eq:vmax} is the positive root of $D_{\mathrm{stop}} = d - d_m$.
\end{proof}

A constant-deceleration profile has $c_b = \tfrac12$ and Aero-VPA's cubic profile $c_b = \tfrac34$. With that paper's parameters ($a_{\max} = 3$\,m/s$^2$, shield radius $d_m = 0.55$\,m, 95th-percentile decision age 45\,ms), $T_r = 0.785$\,s and the cap is 2.21\,m/s at the 3.5\,m barrier range and 4.11\,m/s at the 8\,m depth range. Using $T_r = 0.53$\,s would have given 2.53 and 4.50\,m/s, an overestimate of about 0.3--0.4\,m/s. If a low-power mode raised the decision age to 0.2\,s, the caps would fall to 2.04 and 3.89\,m/s. These figures are computed from the cited parameters under the stated model and are not measurements.

\paragraph{Runtime objective.}
The governor solves, by enumeration over the small set $\mathcal{X}$,
\begin{align}
  (\chi_t, \bar v_t) \in \argmin_{\chi \in \mathcal{X},\ \bar v \ge 0}\quad & -\frac{\bar v}{v_{\mathrm{ref}}} + \lambda_q\,q(\chi) + \mu_{E,t}\,T_g\big[P_{\mathrm{act}}(\bar v) + P_{\mathrm{cmp}}(\chi)\big] \label{eq:gov}\\
  \text{s.t.}\quad & P_{\mathrm{cmp}}(\chi) + w_tP_{\mathrm{ctx}} \le P^{\mathrm{th}}_{\max}(\Theta_t), \qquad E_t - T_g\big[P_{\mathrm{act}}(\bar v) + P_{\mathrm{cmp}}(\chi) + w_tP_{\mathrm{ctx}}\big] \ge E_{\mathrm{res}}(x_t), \notag\\
  & \ell_{99}(\chi) \le 1/f_d(\chi), \qquad \bar v \le v_{\max}(\chi, d_{\mathrm{free},t}), \qquad \textstyle\sum_j f_jB_j \le \eta\,\BW(p), \notag
\end{align}
where $q(\chi)$ is the profiled loss of task quality in a degraded configuration, $\ell_{99}$ the 99th-percentile decision latency, $d_{\mathrm{free},t}$ the free range reported by the shield, and the last constraint is Proposition~\ref{prop:bw} with utilization margin $\eta < 1$. The first term rewards progress. The regulation is predictive through the energy price, which rises when the forecast need exceeds the reserve margin, before any deficit exists:
\begin{equation}
  \mu_{E,t+1} = \Big[\mu_{E,t} + \eta_E\Big(\hat E_{\mathrm{need},t} - \big(E_t - E_{\mathrm{res}}(x_t)\big)\Big)\Big]_+,
  \qquad
  \hat E_{\mathrm{need},t} = \sum_{m \ge m_t}\big(\hat P_{\mathrm{act}}^{(m)} + \hat P_{\mathrm{cmp}}^{(m)}\big)\hat T^{(m)} + \hat\lambda_w\,\hat T_{\mathrm{rem}}\,E_{\mathrm{wake}},
  \label{eq:price}
\end{equation}
with per-milestone durations and powers estimated from $\cM$, $\hat\lambda_w$ the recent cortical wake rate and $E_{\mathrm{wake}}$ the energy of one deliberation. The governor reaches the rest of the system through three existing interfaces and requires no retraining: the configuration $\chi_t$ of the fast loop, the speed cap $\alpha^{\mathrm{allo}}_t = \min\{1, \bar v_t/\norm{r}\}$ of Eq.~\eqref{eq:exec}, and the wake threshold of the LC-NE gate.

\paragraph{LC-NE gate and gain.}
Cortical invocation is triggered by surprise and priced by the governor. The gate computes
\begin{equation}
  s^{\mathrm{LC}}_t = w_1\frac{\sbar_t}{\sigma_{\mathrm{crit}}} + w_2\frac{\mathrm{dwell}_t}{T_{\mathrm{dw}}^{(m_t)}} + w_3\frac{n_{\mathrm{bo},t}}{N_1} + w_4\,o_t,
  \qquad
  w_t = \ind{s^{\mathrm{LC}}_t \ge \theta_{w,t}},\quad \theta_{w,t} = \theta_0 + \kappa_w\,\mu_{E,t}\,E_{\mathrm{wake}},
  \label{eq:lc}
\end{equation}
where $\mathrm{dwell}_t$ is the time spent on the current milestone, $n_{\mathrm{bo},t}$ the number of shield back-off cycles since the last progress event, and $o_t$ the thalamic out-of-distribution score of Section~\ref{sec:othergaps}. Hard causes in $\cC$ bypass the threshold. Following adaptive-gain theory \cite{astonjones2005}, the gate also sets the exploration mode of the solver: in the phasic (exploit) mode the noise is persistent, as in Aero-VPA, and in the tonic (explore) mode, entered when stalls accumulate, fresh noise is drawn at every decision so that the solver samples alternative chunks. Evidence that selective invocation helps is accumulating: routing queries between small and large language models cuts cost at near-constant quality \cite{ding2025bestroute}, and a 0.11M-parameter gate that suppresses unnecessary language generation in a driving VLA yields a $2.54\times$ speed-up together with an 8.9\% gain in success rate \cite{ling2026blue}.

\subsection{Remedies for the documented limitations of the cerebellar loop}
\label{sec:vpafix}

\subsubsection{Multi-milestone phase resets (\texorpdfstring{$M>1$}{M > 1})}
\label{sec:milestones}

VPA's Proposition~5.3 \cite{lee2026vpa} assumes an upper regularity constant $L_E$ and a lower, co-Lipschitz constant $\mu_E$ of the encoder with respect to physical state $y$, both up to a nuisance slack $\delta_\eta$. Under these assumptions the latent gate is sound (it fires only when $\norm{y_t - y_g^{(m)}}_2 < \bar r := (\tau+\delta_\eta)/\mu_E$), it is complete when $\tau > \delta_\eta$ (it fires whenever $\norm{y_t - y_g^{(m)}}_2 < \underline r := (\tau-\delta_\eta)/L_E$), and the residual at each phase onset is therefore bounded by $\bar r$ whatever happened before. The paper is explicit that these are conditional results: the constants were not estimated, the reported run used $M=1$, and no guarantee of non-compounding error is claimed. The mechanisms (M1)--(M3) and a composition result address this.

\paragraph{(M1) Conjunctive, debounced gate.}
A latent distance alone can pass under occlusion or object symmetry. The gate of Eq.~\eqref{eq:bg} becomes
\begin{equation}
  \Gamma_t = \Big[\ \norm{z_t - \zg{m_t}}_2 < \tau_{m_t}\ \wedge\ \Gamma^{(m_t)}(S_t)\ \Big]\ \text{held for } n_{\mathrm{dw}} \text{ consecutive decisions},
  \label{eq:gate}
\end{equation}
where $\Gamma^{(m)}$ is a symbolic proprioceptive precondition delivered in the goal packet (gripper closed, contact force in range, altitude band, waypoint radius). The pointer is monotone, as in the plan-constrained stage pointer of NS-VLA \cite{zhu2026nsvla}, and a phase that exceeds $T_{\mathrm{dw}}^{(m)}$ raises a \textsc{Dwell} interrupt instead of stalling silently.

\paragraph{(M2) Calibrated thresholds.}
VPA scales one threshold $\tau^\star = \kappa\sqrt{2d}\,\gbar$ by the latent scale. We calibrate one threshold per milestone type by split conformal prediction \cite{vovk2005,angelopoulos2023}, which controls the false-pass rate without any regularity assumption.

\begin{lemma}[Conformal control of false passes]
\label{lem:conformal}
Let $s_1,\dots,s_n$ be latent distances $\norm{z - z_g}_2$ of calibration states that lie outside the physical tolerance ball of the milestone, exchangeable with the distance $s_{n+1}$ of a new such state. For $\varepsilon \in (0,1)$ with $k = \lfloor\varepsilon(n+1)\rfloor \ge 1$, let $\tau$ be the $k$-th smallest of $s_1,\dots,s_n$. Then $\Prob(s_{n+1} < \tau) \le k/(n+1) \le \varepsilon$.
\end{lemma}
\begin{proof}
By exchangeability the rank of $s_{n+1}$ among the $n+1$ values is uniform on $\{1,\dots,n+1\}$ up to ties, and $s_{n+1} < \tau$ implies that its rank is at most $k$.
\end{proof}
The guarantee is marginal and per query; it is not uniform over a trajectory, which is one reason the gate also demands the symbolic precondition and a dwell of $n_{\mathrm{dw}}$ decisions.

\paragraph{(M3) Measuring and shaping encoder regularity.}
Simulators expose $y$, so $\hat\mu_E$, $\hat L_E$ and $\hat\delta_\eta$ can be estimated from the envelopes of $\norm{z-z'}_2$ against $\norm{y-y'}_2$ by quantile regression, as VPA's own future-work list proposes. The ratio of the two radii,
\begin{equation}
  \frac{\bar r}{\underline r} = \kappa_E\,\frac{\tau+\delta_\eta}{\tau-\delta_\eta}, \qquad \kappa_E = \frac{L_E}{\mu_E},
  \label{eq:ratio}
\end{equation}
shows why the encoder's condition number matters: with large $\kappa_E$ one must accept either a wide reset radius or a narrow capture ball and hence stalls. Where simulation data are available we add the bi-Lipschitz regularizer
\begin{equation}
  \mathcal{L}_{\mathrm{reg}} = \Exp_{(y,\eta),(y',\eta')}\Big[\big(\mu_0\norm{y-y'}_2 - \norm{z-z'}_2\big)_+^2 + \big(\norm{z-z'}_2 - L_0\norm{y-y'}_2\big)_+^2\Big]
  \label{eq:bilip}
\end{equation}
to the first-stage objective, with targets $\mu_0 \le L_0$ and the first term applied to pairs separated by more than the nuisance scale.

\paragraph{Composition with escalation.}
Phase resets become useful at task level once a failed phase is guaranteed to end, which the \textsc{Dwell} interrupt and the cortex provide.

\begin{proposition}[Phase-wise composition with escalation]
\label{prop:compose}
Consider a task of $M$ phases with per-step costs in $[0,1]$, expert $\pi^\star$ and learner $\hat\pi$, and assume:
\textup{(B1)} VPA's regularity assumptions hold with $\tau > \delta_\eta$, so the gate is sound with radius $\bar r$ and complete with radius $\underline r$;
\textup{(B2)} from every onset state in the ball of radius $\bar r$ around $y_g^{(m-1)}$ (with $y_g^{(0)}$ the common initial state), the expert completes phase $m$ within $T_m$ steps in a state where the gate fires, and its expected phase cost $V^\star_m$ is $L_V$-Lipschitz in the onset state on that ball;
\textup{(B3)} under the state distribution that $\pi^\star$ induces in phase $m$ from the learner's onset distribution, $\hat\pi$ disagrees with $\pi^\star$ with probability at most $\varepsilon_m$ per step;
\textup{(B4)} if phase $m$ is not completed within $T_m$ steps, the cortex completes it at additional cost at most $C_{\mathrm{rec}}$ and returns control within $\bar r$ of $y_g^{(m)}$.
Then
\begin{equation}
  J(\hat\pi) - J(\pi^\star) \;\le\; \sum_{m=1}^{M}\Big[\varepsilon_m\,T_m\,(T_m + C_{\mathrm{rec}}) + 2L_V\,\bar r\Big].
  \label{eq:compose}
\end{equation}
\end{proposition}
\begin{proof}
By soundness and (B4), every phase $m \ge 2$ starts within $\bar r$ of $y_g^{(m-1)}$, whether the previous phase ended by a gate firing or by cortical recovery. Fix a phase and couple $\hat\pi$ and $\pi^\star$ from the learner's onset state $y_0$ with common randomness. By (B3) and a union bound over at most $T_m$ steps, the two agree throughout the phase with probability at least $1 - T_m\varepsilon_m$ \cite{ross2010}; on that event the learner follows the expert's trajectory, the gate fires by (B2), and the learner pays the expert's cost. Otherwise it pays at most $T_m$ before the timeout and at most $C_{\mathrm{rec}}$ after it. Hence the learner's expected cost in phase $m$ is at most $V^\star_m(y_0) + \varepsilon_mT_m(T_m + C_{\mathrm{rec}})$. The expert's own onset lies within $\underline r \le \bar r$ of the same milestone (as $\mu_E \le L_E$), so the two onsets are at most $2\bar r$ apart and $V^\star_m(y_0)$ exceeds the expert's own expected phase cost by at most $2L_V\bar r$. Summing over phases gives \eqref{eq:compose}.
\end{proof}

\begin{corollary}[Milestone density]
\label{cor:density}
With equal phases $T_m = T/M$ and $\varepsilon_m = \varepsilon$, the bound \eqref{eq:compose} equals $\varepsilon T^2/M + \varepsilon TC_{\mathrm{rec}} + 2ML_V\bar r$. It is minimized at $M^\star = T\sqrt{\varepsilon/(2L_V\bar r)}$, where it equals $2T\sqrt{2\varepsilon L_V\bar r} + \varepsilon TC_{\mathrm{rec}}$: linear in $T$, against $\varepsilon T^2$ for monolithic behavior cloning \cite{ross2010}.
\end{corollary}

Corollary~\ref{cor:density} gives the cortex a quantitative rule for how densely to place milestones, and it exposes the trade-off: more milestones shorten the stretches over which errors compound, but each transition costs a reset of size $\bar r = (\tau+\delta_\eta)/\mu_E$. The result does not contradict VPA's caution. Within a phase errors may still compound, which is the $T_m^2$ term; what the architecture adds is that a compounding phase is cut off by a timeout and repaired by the cortex. Every quantity in \eqref{eq:compose} is measurable in simulation (Section~\ref{sec:eval}).

\subsubsection{The mini-batch VICReg rank conflict}
\label{sec:vicreg}

VPA regularizes its latent space with the variance hinge $v(Z) = \tfrac1d\sum_j \max\big(0, \gamma - \sqrt{[C(Z)]_{jj}+\epsilon}\big)$ and the covariance penalty $c(Z) = \tfrac1d\sum_{i\ne j}[C(Z)]_{ij}^2$ on the batch covariance $C(Z) = \tfrac{1}{B-1}\sum_b (Z_b - \bar Z)(Z_b-\bar Z)^\top$ \cite{bardes2022vicreg}. Its Proposition~5.2 observes that both terms can vanish on a batch only if $B > d$, and that at the batch size and latent dimension of the reported run ($B = 64$, $d=256$) they cannot, because $\rank C(Z) \le B-1 = 63$. The conflict can be quantified.

\begin{proposition}[Mini-batch floor of the covariance penalty]
\label{prop:vicfloor}
Let $B \le d$ and let $Z \in \R^{B\times d}$ be any batch with $v(Z) = 0$. Then
\begin{equation}
  c(Z) \;\ge\; (\gamma^2-\epsilon)^2\,\frac{d-B+1}{B-1}.
  \label{eq:vicfloor}
\end{equation}
For $B = 64$, $d = 256$, $\gamma = 1$ and $\epsilon = 10^{-4}$ the right-hand side is $3.06$.
\end{proposition}
\begin{proof}
$v(Z) = 0$ means $C_{jj} \ge s^2 := \gamma^2-\epsilon$ for all $j$. Let $R = D^{-1/2}CD^{-1/2}$ with $D = \diag(C)$; $R$ is positive semidefinite with unit diagonal and rank at most $\rho = B-1$. Its nonzero eigenvalues sum to $\operatorname{tr}R = d$, so by the Cauchy--Schwarz inequality $\norm{R}_F^2 \ge d^2/\rho$ and $\sum_{i\ne j}R_{ij}^2 \ge d^2/\rho - d = d(d-\rho)/\rho$. Since $C_{ij}^2 = R_{ij}^2C_{ii}C_{jj} \ge s^4R_{ij}^2$, we get $c(Z) \ge s^4(d-\rho)/\rho$.
\end{proof}

The floor is reached only by batch-specific correlation structures, so a fixed encoder sits above it. For Gaussian latents with identity population covariance, each off-diagonal sample covariance has variance $1/(B-1)$ and therefore $\Exp[c(Z)] = (d-1)/(B-1) = 4.05$ at $(64, 256)$, although the population is perfectly decorrelated; a Monte Carlo check over 2{,}000 batches gives 4.050 (standard error 0.002). At the reported weights ($\lambda_v = 25$, $\lambda_c = 1$) the covariance term thus contributes an offset and gradient noise that carry no information about population decorrelation, and the running scale $\gbar$ that sets $\tau^\star$ is learned under that pressure. We consider three remedies. Gradient accumulation is not one of them, because the covariance is formed per micro-batch.

\begin{proposition}[Unbiased split-batch estimator]
\label{prop:unbiased}
Split an i.i.d.\ batch into disjoint halves $Z^{a}, Z^{b}$ with at least two samples each and define $\hat c_\times(Z) = \tfrac1d\sum_{i\ne j}[C(Z^{a})]_{ij}[C(Z^{b})]_{ij}$. If the latents have population covariance $\Sigma$, then $\Exp[\hat c_\times(Z)] = \tfrac1d\sum_{i\ne j}\Sigma_{ij}^2$ for every $B \ge 4$ and every $d$. In particular the expectation vanishes if and only if $\Sigma$ is diagonal.
\end{proposition}
\begin{proof}
The halves are independent and each sample covariance with the $1/(n-1)$ normalization is unbiased, so $\Exp\big[[C(Z^a)]_{ij}[C(Z^b)]_{ij}\big] = \Sigma_{ij}^2$.
\end{proof}

\emph{(V-a)} Replace $c(Z)$ by $\hat c_\times(Z)$. Its gradient is an unbiased estimate of the gradient of the population penalty, at the cost of higher variance; a negative value on an individual batch is harmless under stochastic optimization. In a numerical check with a correlated Gaussian population whose true penalty is $0.626$, $\hat c_\times$ averaged $0.625$ (standard error $0.002$) over 2{,}000 batches while $c(Z)$ averaged $4.68$.

\emph{(V-b)} Keep a first-in-first-out queue of the latents of $Q$ past batches from the momentum target encoder that VPA already maintains, following MoCo \cite{he2020moco}, and form the covariance over all $QB$ samples with gradients through the current batch only. The rank bound becomes $\min\{d, QB-1\}$, so full rank needs $Q \ge \lceil(d+1)/B\rceil = 5$ at $(64,256)$.

\emph{(V-c)} Partition the $d$ dimensions into groups of at most $B-1$ (eight groups of 32), penalize within-group off-diagonals, which a rank-63 batch can satisfy exactly, and redraw the partition at every step so that all pairs are covered in expectation.

In all cases representation health is monitored on at least $10d$ held-out latents (effective rank, per-dimension scale, drift of $\tau^\star$), not on training batches.

\subsubsection{Copycat causal confusion}
\label{sec:copycat}

\paragraph{Evidence.}
Aero-VPA's behavior-cloned policy reached a median open-loop error of 0.02\,m/s on expert frames and succeeded on none of 60 missions. Swapping the previous command $\abar_t$ changed its output by 0.85\,m/s; swapping the image or the goal changed it by 0.01\,m/s. Withholding $\abar_t$ moved the shortcut to the measured velocity. DAgger brought 21.1\%, a second round fell to 12.8\%, and four third-round recipes (withholding $\abar_t$, withholding $\abar_t$ and velocity, state dropout, keyframe weighting) stayed at 11.1--15.6\%, with error on the policy's own states near 0.5\,m/s \cite{lee2026aerovpa}. This is the copycat form of causal confusion \cite{dehaan2019,wen2020copycat,codevilla2019}, and it resisted the standard input-level and weighting remedies \cite{wen2021keyframe}.

\paragraph{Two hypotheses.}
The record admits two explanations that call for different repairs.

\emph{Objective shortcut:} expert commands are smooth, so persistence explains almost all of their variance and the innovations that matter near obstacles carry almost no loss mass.

\emph{Representation insufficiency:} the frozen latent, trained by next-latent prediction on expert data, may not expose the variables that determine a change of command (bearing and clearance of obstacles), in which case the solver cannot use vision even when persistence fails.

A probe separates them. Fit linear and small non-linear probes from frozen $z_t$ to (i) clearance along the heading and (ii) the expert innovation $A_t - \mathbf{1}\abar_t^\top$ on the policy's own states. Low probe accuracy indicts the representation; high accuracy with a copying policy indicts the objective.

\paragraph{Remedies.}

\emph{(K1) Efference-copy routing.} The cerebellum receives a copy of the outgoing command to predict its sensory consequences, the Smith-predictor arrangement \cite{smith1957,miall1993}. We keep $\abar_t$ and measured velocity as inputs of the forward model $P_\omega$ and of the executor's boundary conditions, and remove them from the solver's conditioning $e_t$, which then sees the delay-compensated latent $\hat z_{t+\nu}$ and the goal. Since withholding alone was insufficient in Aero-VPA, K1 is a structural precondition for the remedies that follow and not a remedy by itself.

\emph{(K2) Innovation-normalized targets.} Write $A_t = \mathbf{1}_H\abar_t^\top + \Delta_t$ and train the flow on $\tilde\Delta_t = \Delta_t \oslash s_\Delta$, where $s_\Delta$ is the per-dimension standard deviation of innovations on the policy's own states. Persistence is then the prediction $\tilde\Delta_t = 0$, whose normalized mean-square error is one by construction instead of the square of a few centimeters per second, so copying is no longer near-optimal; this extends residual action prediction \cite{chuang2022residual} to flow-matching chunks.

\emph{(K3) Interventional aggregation.} During on-policy collection we perturb the executed command, $\mathrm{do}(\abar_t \leftarrow \abar_t + \omega_t)$ with bounded $\omega_t$ as in noise-injected imitation \cite{laskey2017dart}, and query the privileged expert on the resulting states. The perturbation decorrelates the previous command from the label, which the swap test showed to be the dominant dependence. The swap test itself becomes a training penalty on the part of the chunk beyond the cross-fade window $\mathcal{T}_{\mathrm{tail}}$:
\begin{equation}
  \mathcal{L}_{\mathrm{swap}} = \Exp\,\big\lVert\,\big[\Phi_K(\xi; e_t) - \Phi_K(\xi; e_t[\abar_t \leftarrow \abar'])\big]_{\mathcal{T}_{\mathrm{tail}}}\big\rVert_F^2 ,
  \label{eq:swap}
\end{equation}
where $\Phi_K$ is the $K$-step Euler map and $\abar'$ is drawn from another sample; under K1 the substitution acts through $\hat z_{t+\nu}$.

\emph{(K4) Control-relevant latent supervision.} If the probe indicts the representation, the last encoder blocks are trained jointly with auxiliary heads that predict quantities the deterministic shield already computes from depth without privileged information: nearest clearance, its bearing, and the barrier margins. These labels are free and are also available on the real vehicle.

\emph{(K5) Feedback-error learning from the shield.} In Kawato's scheme the output of a feedback controller is the teaching signal of the inverse model \cite{kawato1987,kawato1999}. The shield is such a controller. On ticks where it alters the command by more than a tolerance through velocity projection (not during back-off maneuvers), the executed command supervises the first knots of the chunk:
\begin{equation}
  \mathcal{L}_{\mathrm{FEL}} = \Exp_{t \in \mathcal{T}_\Pi}\big\lVert [A_t]_{1:h} - \sg\big(a^{\mathrm{exe}}_{t:t+h}\big)\big\rVert_F^2 .
  \label{eq:fel}
\end{equation}
Unlike the privileged expert, this teacher exists at deployment. It is safe but not goal-optimal, so $\mathcal{L}_{\mathrm{FEL}}$ enters with a small weight. A complementary distal signal \cite{jordan1992} back-propagates latent goal progress through the frozen action-conditioned $P_\omega$. Each of K1--K5 is an ablation in Section~\ref{sec:eval}; given the record, none is assumed to work.

\subsubsection{Sim-to-real transfer}
\label{sec:sim2real}

Neither VPA nor Aero-VPA has been deployed on hardware. We split the gap into four components and give each a mechanism within the eight-part structure.

\emph{(S1) Vision.} The from-scratch encoder is replaced by a frozen, distilled self-supervised backbone such as DINOv2 \cite{oquab2024dinov2} or V-JEPA~2 \cite{assran2025vjepa2} (initialization from a pre-trained encoder is already supported by the VPA implementation), with the linear head $W_{\mathrm{cc}}$ and the projector to $d = 256$ trained as before and visual domain randomization \cite{tobin2017dr} applied in simulation. The budget stays inside the bandwidth argument: a ViT-S-class encoder of about 22M parameters raises the reference weight traffic from 43.6 to 65.4\,MB per decision in FP16, a floor of 0.96\,ms at 68\,GB/s.

\emph{(S2) Dynamics.} Dead time and lag are identified on the vehicle and enter the forward model and Proposition~\ref{prop:speed} directly. Residual model error is absorbed by an embodiment-gated adapter on $P_\omega$ of the form \eqref{eq:adapter}, fitted on logged real transitions with the self-supervised prediction loss, which needs neither rewards nor an expert \cite{hansen2021pad}; Proposition~\ref{prop:noninterf} guarantees that the simulation behavior remains available under the original token.

\emph{(S3) Calibration.} Thresholds are not transferred. The uncertainty thresholds $\sigma_{\mathrm{lo}}, \sigma_{\mathrm{crit}}$ and the gate thresholds $\tau_m$ are recalibrated on real validation data by the conformal procedure of Lemma~\ref{lem:conformal}, and the shield margins are inflated by the measured depth and odometry error.

\emph{(S4) Label-free adaptation signals.} Three signals remain available on the real system without privileged state: forward prediction error, shield-derived geometry (K4) and shield corrections (K5). Any parameter change they produce passes through the promotion gate of Section~\ref{sec:swr}; nothing is promoted online during flight.

The staged ladder with its gates is part of the verification protocol in Section~\ref{sec:ladder}.

\subsection{Integration bottlenecks of the unified pipeline}
\label{sec:integration}

\subsubsection{Cross-frequency synchronization jitter}
\label{sec:jitter}

\paragraph{Evidence.}
Coupling a 100\,Hz executor to a slower decision loop is not free. In Aero-VPA's simulation runs the decisions and the executor ticks shared one single-threaded process; the 95th-percentile decision compute time was 29--33\,ms and decision age 41--45\,ms, and although the executor nominally ran at 100\,Hz, the median over missions of the longest setpoint gap was 0.10\,s, with maxima of 0.13--0.18\,s \cite{lee2026aerovpa}. The fast clock was starved by the slow one.

\paragraph{(J1) Capture-time indexing and cross-fade.}
A chunk $A_k$ computed from an image captured at $t_k$ defines a reference $a_k(\tau)$ by interpolating its knots at $(\tau - t_k)/\Delta$ for $\tau \in [t_k, t_k + H\Delta]$, as in Aero-VPA; latency then shifts the read index and does not delay the action. When the next chunk becomes available at time $\tau_s$, the brainstem blends over a window $w$:
\begin{equation}
  r(\tau) = \big(1-\lambda(\tau)\big)\,a_k(\tau) + \lambda(\tau)\,a_{k+1}(\tau), \qquad \lambda(\tau) = \min\!\Big\{1, \max\!\Big\{0, \frac{\tau-\tau_s}{w}\Big\}\Big\}.
  \label{eq:blend}
\end{equation}

\begin{proposition}[Jitter tolerance of time-indexed chunks]
\label{prop:jitter}
Assume each $a_k$ is $L_a$-Lipschitz in time on its horizon and consecutive chunks satisfy $\norm{a_{k+1}(\tau) - a_k(\tau)} \le \varepsilon_c$ where both are defined. Then (i) the blended reference \eqref{eq:blend} is Lipschitz with constant $L_a + \varepsilon_c/w$, whatever the switching time $\tau_s$; and (ii) if decisions are issued with period $T_d$ and chunk age at most $\ell_{\max}$, the reference stays defined through $n_{\mathrm{miss}}$ consecutive missed decisions provided
\begin{equation}
  H\Delta \;\ge\; (n_{\mathrm{miss}}+1)\,T_d + \ell_{\max} + w ,
  \label{eq:validity}
\end{equation}
and this condition is necessary in the worst case.
\end{proposition}
\begin{proof}
(i) Almost everywhere $\dot r = (1-\lambda)\dot a_k + \lambda\dot a_{k+1} + \dot\lambda\,(a_{k+1}-a_k)$ with $\abs{\dot\lambda} \le 1/w$, so $\norm{\dot r} \le L_a + \varepsilon_c/w$. (ii) Chunk $k$ is in use until the next delivered chunk has finished its cross-fade. After $n_{\mathrm{miss}}$ misses that chunk is number $k + n_{\mathrm{miss}} + 1$, available no later than $t_k + (n_{\mathrm{miss}}+1)T_d + \ell_{\max}$ and fully blended $w$ later, and chunk $k$ is defined until $t_k + H\Delta$.
\end{proof}

With Aero-VPA's values ($H\Delta = 0.32$\,s, $w = 0.04$\,s, $\ell_{\max} \approx 0.045$\,s), condition \eqref{eq:validity} tolerates six consecutive misses at $T_d = 33$\,ms and three at 50\,ms, which is consistent with that system's rule of commanding zero velocity when no decision arrives within 0.3\,s. The consistency $\varepsilon_c$ is not controlled by training; Aero-VPA's noise persistence bounds it through Lipschitz constants that are themselves unmeasured, so $\varepsilon_c$ and $L_a$ are logged quantities in the protocol. Inpainting the overlap of successive chunks, as in real-time chunking \cite{black2025rtc}, is an alternative way to enforce consistency.

Part (i) covers one cross-fade at a time, which requires successive chunks to arrive at least $w$ apart. At $T_d = 33$\,ms and $w = 40$\,ms they do not: a new chunk arrives while the previous fade is still in progress. The brainstem then applies \eqref{eq:blend} to the running reference, $r \leftarrow (1-\lambda)\,r + \lambda\,a_{k+2}$. Condition \eqref{eq:validity} is unchanged, because a chunk is still read only until the fade to its successor ends, but the Lipschitz constant grows. The running reference is a convex combination of $a_k$ and $a_{k+1}$ and can differ from $a_{k+2}$ by $2\varepsilon_c$, so with at most two fades active at a time the differentiation in the proof gives the constant $L_a + 3\varepsilon_c/w$. The larger constant is needed: for parallel ramps offset by $\varepsilon_c$ whose arrivals are $\delta < w$ apart, the slope at the start of the overlap is $L_a + (3 - \delta/w)\,\varepsilon_c/w$, and in the numerical check of Appendix~\ref{app:verify} ($L_a = 2$, $\varepsilon_c = 0.25$, $\delta = 33$\,ms) it exceeds $L_a + \varepsilon_c/w$ by a factor of 1.89. A window $w \le T_d - (\ell_{\max} - \ell_{\min})$, with $\ell_{\min}$ the smallest chunk age, avoids the overlap.

\paragraph{(J2) Partitioned scheduling.}
The brainstem tick and the shield run on an isolated real-time thread, the fast loop on the accelerator, the governor and hippocampal writes at low priority, and the cortex offboard or in a separate context whose token rate is capped by Proposition~\ref{prop:bw}. Under rate-monotonic priorities, $n$ periodic tasks on one core are schedulable if their utilization is at most $n(2^{1/n}-1)$ \cite{liu1973rm}; a shield update of about 3\,ms at a 10\,ms tick uses 0.3 of the reflex core. At 1\,kHz ticks the barrier is evaluated at every tick and the depth memory is updated at the camera rate.

\paragraph{(J3) Nested clocks.}
$T_d = n_d\delta_b$ and $T_g = n_gT_d$ remove beat frequencies between loops. Every message carries its capture time from one monotonic clock, and an offboard cortex is time-synchronized with the vehicle.

\paragraph{(J4) Goal staleness.}
A goal packet is computed from a snapshot that may be seconds old. It is accepted only if the world has not moved too far in latent space,
\begin{equation}
  D_{\mathrm{stale}} = \frac{\norm{z_{\mathrm{now}} - z_{\mathrm{snap}}}_2}{\sqrt{2d}\,\gbar} \;\le\; \kappa_{\mathrm{stale}},
  \label{eq:stale}
\end{equation}
which uses the normalization of $\tau^\star$; otherwise the packet is refused and a fresh interrupt is raised. This is the robotic counterpart of the interface drift during deliberation that has been documented for GUI agents \cite{chen2026fourclocks}.

\subsubsection{Arbitration between the deterministic shield and cortical replanning}
\label{sec:arbitration}

\paragraph{Evidence.}
Aero-VPA's shield bought safety at the price of liveness: timeouts rose from 2.8\% to 23.3\%, and timed-out missions reached a median 71\% of their waypoints and spent 25.0\,s under the blind-motion speed cap, against 11.4\,s for successful ones \cite{lee2026aerovpa}. A cortex that replans without knowing what the shield forbids will reissue the blocked goal, and a shield that the cortex can override guarantees nothing. Rules (A1)--(A5) settle the conflict.

\paragraph{(A1) One writer, fixed priority.}
Only the brainstem writes to the actuators, and the order of authority is fixed in the manner of layered control \cite{brooks1986}: shield $\succ$ hypothalamic caps $\succ$ amygdala attenuation $\succ$ cerebellar chunk $\succ$ basal-ganglia selection $\succ$ cortical goals. The cortex may choose shield parameters from a pre-verified set $\Xi$; the set does not contain ``off''.

\begin{proposition}[Shield supremacy]
\label{prop:supremacy}
Suppose the shield map $\Pi$ renders a set $\cC_{\mathrm{safe}}$ forward invariant for the plant under every input signal: for each $x \in \cC_{\mathrm{safe}}$ and each candidate command $a$, applying $\Pi(x,a)$ keeps the next state in $\cC_{\mathrm{safe}}$. Then in the architecture of Eq.~\eqref{eq:exec}, $x_0 \in \cC_{\mathrm{safe}}$ implies $x_n \in \cC_{\mathrm{safe}}$ for all ticks $n$, for arbitrary behavior of the cortex, basal ganglia, cerebellum, governor and consolidation engine, including arbitrary goal packets and arbitrary updates of learned parameters.
\end{proposition}
\begin{proof}
By induction on $n$: all other modules influence the plant only through the candidate command passed to $\Pi$, and the hypothesis holds for every candidate.
\end{proof}

Proposition~\ref{prop:supremacy} is an assume--guarantee statement. It places the whole safety burden on verifying $\Pi$ and none on the learned parts. Analytical control-barrier filters satisfy the hypothesis under their model assumptions \cite{ames2017cbf,ames2019cbf}, and shielding of learned policies by a verified monitor is established practice \cite{alshiekh2018shield}. Aero-VPA's map-free shield does not satisfy it: its authors state that it carries no formal guarantee, because it evaluates constraints at a predicted position, projects sequentially and cannot constrain unobserved obstacles. The architectural consequence stands either way: consolidation and replanning cannot make the system less safe than its shield.

\paragraph{(A2) Asymmetric commands.}
Requests that only reduce motion (stop, slow down) are accepted from any level without validation, the analogue of the hyperdirect pathway \cite{nambu2002}. Requests that add motion pass the checks of (A4).

\paragraph{(A3) Shield-aware replanning.}
Every interrupt carries a summary $b_t$ of the active constraints: the nearest barrier points in the body frame, a free-range histogram over azimuth sectors, and whether a retrace path exists. The cortex conditions on $b_t$, and a goal packet whose first milestone lies in a sector with free range below a minimum is refused before it reaches the fast loop.

\paragraph{(A4) Epoch fencing.}
Each interrupt increments the epoch $j$. A packet is installed only if $\mathrm{ack} = j$, its age is within TTL, $D_{\mathrm{stale}} \le \kappa_{\mathrm{stale}}$, its milestones are admissible (Section~\ref{sec:othergaps}) and the check of (A3) passes. A plan that answers a superseded interrupt is thereby discarded, as with fencing tokens in distributed systems.

\paragraph{(A5) Escalation ladder.}
Blocked situations are handled by levels with budgets. \emph{L0}: shield projection and attenuation on every tick. \emph{L1}: shield-local recovery (back-off along breadcrumbs, nudge), at most $N_1$ attempts. \emph{L2}: basal-ganglia re-selection of an alternative primitive or a consolidated recovery rule, with the solver in its exploratory mode, at most $N_2$ attempts. \emph{L3}: cortical replanning with $b_t$ while the subcortex holds, at most $N_3$ replans, each bounded by $T_C^{\max}$. \emph{L4}: terminal safe behavior (hover and land, or park) and a request to the operator. A progress event is a milestone advance or a new best distance to the current milestone that improves the previous best by at least $\delta_p$.

\begin{proposition}[Bounded escalation]
\label{prop:ladder}
Suppose a stall is declared when no progress event occurs for $T_{\mathrm{det}}$, level $\ell \in \{1,2,3\}$ allows at most $N_\ell$ attempts of duration at most $T_\ell$, and the attempt counters reset only on progress events. Then after any progress event, either another progress event occurs or the system is in L4 within $T_{\mathrm{esc}} = T_{\mathrm{det}} + \sum_{\ell=1}^{3}N_\ell T_\ell$. If at most $M_{\max}$ milestones are issued per mission and each starts at distance at most $D_0$, the mission terminates, in success or in L4 unless a collision ends it earlier, within $\big(M_{\max}(1 + \lceil D_0/\delta_p\rceil) + 1\big)\,T_{\mathrm{esc}}$.
\end{proposition}
\begin{proof}
Between progress events the counters only increase, so after a stall is declared at most $N_1 + N_2 + N_3$ attempts occur before L4, which bounds the interval by $T_{\mathrm{esc}}$. Each milestone admits one advance and at most $\lceil D_0/\delta_p\rceil$ distance records, which bounds the number of progress events.
\end{proof}

The ladder turns silent timeouts into either a replan that knows the shield's constraints or an explicit terminal behavior. Whether it also recovers the success that Aero-VPA's shield lost to timeouts is an empirical question (Hypothesis~\ref{hyp:arb}).

\subsubsection{Further cross-module gaps}
\label{sec:othergaps}

\emph{(G1) Goal-latent interface.} VPA needs $\zg{m}$ in the latent space of $E_\psi$, and a language model does not produce such vectors. Three routes exist: retrieve a past keyframe from $\cM$ and encode it, which is cheap and in-support by construction; generate a goal image and encode it, which is slow and may leave the data manifold; or project with $P_\downarrow$ (Eq.~\ref{eq:cortex}), which is fast and can be trained offline on triples of instruction, current latent and later milestone latent that successful episodes in $\cM$ supply without annotation. Any proposed goal is admitted only if its $k$-nearest-neighbor distance to the latents in $\cM$ is below a calibrated quantile; otherwise the system falls back to retrieval.

\emph{(G2) Uncertainty blind spot.} The ensemble heads share one encoder, and Aero-VPA notes that the ensemble can miss encoder failures. The thalamus also exports a second score $o_t$, the $k$-nearest-neighbor distance of the pre-projection class token to a bank of training features normalized by a calibrated quantile, which enters Eq.~\eqref{eq:lc} and raises \textsc{Novel}.

\emph{(G3) Consolidating the wrong lesson.} A cortical recovery can succeed by luck or by a route that is unsafe elsewhere. Consolidated primitives act below the shield like any other chunk (Proposition~\ref{prop:supremacy}), they are promoted only through the gate of Section~\ref{sec:swr}, the registry is versioned for rollback, and vocabulary growth per cycle is capped.

\emph{(G4) Link loss.} With an offboard cortex, a missed keep-alive raises \textsc{Link}; the fast loop completes the milestones it already holds and then enters L4. It never waits on the link.

\section{Proposed Evaluation and Sim-to-Real Verification Protocol}
\label{sec:eval}

No part of \sysname{} beyond the published VPA and Aero-VPA components has been run. This section registers how the design is to be tested: benchmarks, hypotheses with decision rules, ablations, metrics, and the gates between simulation and hardware.

\subsection{Principles and statistics}
\label{sec:stats}

Hypotheses, metrics and decision rules are fixed before any run, and refuted hypotheses are reported. Comparisons are paired: all arms fly the same missions with the same seeds, proportions are compared with exact McNemar tests \cite{mcnemar1947} and reported with Wilson intervals \cite{wilson1927}, and the primary family of tests is corrected by Holm's procedure \cite{holm1979}. Every configuration is trained with at least three seeds, since both source preprints report single-seed results. Development and test worlds are disjoint, which removes a threat that Aero-VPA lists for itself (its shield was revised on test missions). For sizing, detecting a 15-point gain over a 52.2\% baseline with 80\% power at a two-sided level of 0.05 needs about 167 missions per arm in an unpaired comparison and fewer in a paired one; we fix 180 paired missions over 36 unseen worlds per condition, matching Aero-VPA's primary comparison, and 50 trials per task on LIBERO.

\subsection{Benchmarks}
\label{sec:bench}

\emph{Manipulation.} All LIBERO suites \cite{liu2023libero} under the standard protocol; multi-milestone variants with $M \in \{2,\dots,6\}$ obtained by inserting intermediate goal images; and perturbations of lighting, camera pose, distractors and sensor noise. Simulators that expose the physical state $y$ supply the regularity estimates of Section~\ref{sec:milestones}.

\emph{Aerial.} The PX4 \cite{meier2015px4} software-in-the-loop forest benchmark of Aero-VPA, extended with moving obstacles and with cul-de-sac layouts in which a narrow field of view defeats local recovery.

\emph{Recurrent anomalies.} A new suite in which anomaly classes recur across missions with randomized instances (a blocked corridor that needs a detour, a stuck drawer that needs a re-grasp), split into consolidation instances and held-out instances.

\emph{Embedded.} Hardware-in-the-loop runs on a Jetson Orin Nano at 7, 15 and 25\,W with FP16 inference, logging power and junction temperature.

\subsection{Hypotheses}
\label{sec:hyp}

\begin{hypothesis}[Latency, bandwidth and jitter]
\label{hyp:lat}
On the Orin Nano at 15\,W, the fast loop meets a 99th-percentile network latency of 20\,ms and a 99th-percentile decision age of 50\,ms (the untested embedded targets of Aero-VPA). With partitioned scheduling the longest setpoint gap stays below two ticks on every mission. With a co-located planner whose token rate is capped by Proposition~\ref{prop:bw}, the 99th-percentile fast-loop latency rises by at most 10\%. \emph{Refuted} if any bound fails.
\end{hypothesis}

\begin{hypothesis}[Multi-milestone resets]
\label{hyp:ms}
On tasks with $M>1$: (a) measured onset residuals satisfy $r_k \le (\tau + \hat\delta_\eta)/\hat\mu_E$ in at least 95\% of transitions; (b) the conformal gate keeps the false-pass rate at or below its target $\varepsilon$; (c) the conjunctive gate with dwell escalation achieves higher success than the latent-only gate; and (d) excess cost as a function of $M$ has an interior minimum within a factor of two of $M^\star$ computed from measured $\varepsilon$, $L_V$ and $\bar r$ (Corollary~\ref{cor:density}).
\end{hypothesis}

\begin{hypothesis}[Covariance estimation]
\label{hyp:vic}
At $B=64$, $d=256$, training with the split-batch estimator or the feature queue yields a higher effective rank of the held-out latent covariance and a smaller seed-to-seed variance of $\gbar$ than the baseline penalty, with no loss of downstream success.
\end{hypothesis}

\begin{hypothesis}[Copycat]
\label{hyp:copy}
The probe of Section~\ref{sec:copycat} separates the two explanations. With remedies K1--K5, the ratio of output sensitivity to the previous command and to the image or goal (0.85 against 0.01\,m/s in the baseline) falls below one, the error on the policy's own states falls below the baseline's 0.5\,m/s, and unshielded closed-loop success exceeds the best DAgger checkpoint's 21.1\%. Each remedy is also tested alone.
\end{hypothesis}

\begin{hypothesis}[Consolidation]
\label{hyp:swr}
On the recurrent-anomaly suite, the cortical wake rate for consolidated anomaly classes on held-out instances decreases over consolidation cycles and by at least half after three cycles; success on previously installed skills is non-inferior with margin $\delta_{\mathrm{NI}} = 5$ points; the false-recruitment rate stays below 1\% of routine decisions; and outputs for old primitives are bit-identical before and after installation, the direct test of Proposition~\ref{prop:noninterf}.
\end{hypothesis}

\begin{hypothesis}[Allostasis]
\label{hyp:allo}
Against reactive throttling, the governor produces no violation of the thermal limit or the energy reserve, at least equal mission completion, and lower energy per completed mission. In braking tests, measured stopping distances stay within $D_{\mathrm{stop}}$ of Eq.~\eqref{eq:dstop} in at least 99\% of trials with identified $T_{\mathrm{dead}}$ and $T_{\mathrm{lag}}$.
\end{hypothesis}

\begin{hypothesis}[Arbitration]
\label{hyp:arb}
With shield-aware replanning and the escalation ladder, the timeout rate falls below that of the shield alone (23.3\% in Aero-VPA) at a non-inferior crash rate (22.2\%); no packet with a superseded epoch is installed; no mission exceeds the bound of Proposition~\ref{prop:ladder}; and every mission ends in success, in the terminal safe behavior, or in a recorded collision, with no silent stall.
\end{hypothesis}

\subsection{Ablations}
\label{sec:ablations}

Table~\ref{tab:ablations} lists the ablations. Each removes or replaces one part and is run on the benchmark where that part matters most.

\begin{table}[t]
 \caption{Ablation plan. One brain part or mechanism is removed or replaced per row.}
  \centering
  \footnotesize
  \renewcommand{\arraystretch}{1.22}
  \begin{tabularx}{\textwidth}{@{}l L{3.0cm} Y L{2.4cm}@{}}
    \toprule
    & Part & Arms & Primary metric \\
    \midrule
    A1 & Cortex & Fixed goal packet; clocked invocation every $T$ seconds; surprise-gated invocation (LC-NE) & Success; cortical tokens per mission \\
    A2 & Amygdala & No shield; shield without uncertainty attenuation; attenuation without shield; both & Collisions; timeouts \\
    A3 & Hippocampus & No consolidation; unprioritized replay; full fine-tuning without gating; skill-gated adapters & Wake-rate decay; forgetting \\
    A4 & Hypothalamus & Fixed power mode; reactive throttling; allostatic governor & Energy per mission; violations \\
    A5 & Basal ganglia & Latent gate; with symbolic precondition; with dwell; variance-scaled against conformal threshold & False passes; stalls \\
    A6 & Cerebellum (forward) & Solver without $\hat z_{t+\nu}$ in $e_t$; single head; five heads & Success; AUROC of $\sbar$ \\
    A7 & Cerebellum (inverse) & K1--K5 singly and combined; $K \in \{1,2,3\}$ & Swap sensitivity; success \\
    A8 & Thalamus & From-scratch encoder; frozen distilled backbone; baseline, split-batch, queue and grouped covariance penalties & Success; effective rank \\
    A9 & Brainstem & Single-threaded against partitioned scheduling; with and without capture-time indexing; cross-fade width & Setpoint gap; $\varepsilon_c$ \\
    A10 & Association tracts & Retrieved, generated and projected goals; with and without the admissibility test & Refusal rate; success \\
    \bottomrule
  \end{tabularx}
  \label{tab:ablations}
\end{table}

\subsection{Safety, latency and resource metrics}
\label{sec:metrics}

\emph{Task:} success rate, completion time, timeouts.

\emph{Safety:} collision rate, minimum clearance, fraction of ticks with shield intervention, spurious fallbacks per 60\,s (about 0.05 in Aero-VPA's calibration), false-pass rate of the milestone gate, and the area under the ROC curve of $\sbar$ and $o_t$ as predictors of failure.

\emph{Timing:} median, 95th and 99th percentiles of per-module latency and of decision age, longest setpoint gap, deadline-miss ratio, and the measured $\varepsilon_c$ and $L_a$ of Proposition~\ref{prop:jitter}.

\emph{Resources:} energy per mission, peak junction temperature, time per power mode, and weight traffic in GB/s against Eq.~\eqref{eq:bwsched}.

\emph{Hierarchy:} cortical wakes per mission by cause, cortical tokens per mission, refusals on the D-bus by reason, and the histogram of escalation levels.

\emph{Learning:} effective rank and scale of the latent covariance, probe accuracy, swap sensitivity, wake-rate decay and false recruitment.

\subsection{Sim-to-real ladder}
\label{sec:ladder}

Table~\ref{tab:ladder} gives the stages and the gate that must be passed before the next stage begins. Stages S2--S4 follow the physical-trial plan announced in Aero-VPA; the gates for the new modules and stages S1 and S5 are added here. A manipulation counterpart replaces flight stages by supervised, force-limited execution on a fixed-base arm with the same gate logic.

\begin{table}[t]
 \caption{Staged sim-to-real verification. A stage starts only when the gate of the previous one is met.}
  \centering
  \footnotesize
  \renewcommand{\arraystretch}{1.22}
  \begin{tabularx}{\textwidth}{@{}l L{3.4cm} Y Y@{}}
    \toprule
    & Stage & What is exercised & Gate to proceed \\
    \midrule
    S0 & Software in the loop & Full eight-part loop in simulation; all ablations & H\ref{hyp:ms}--H\ref{hyp:swr} and H\ref{hyp:arb} decided; shield timing within the tick \\
    S1 & Hardware in the loop & Fast loop, shield and governor on the Jetson module with simulated sensors and vehicle & H\ref{hyp:lat} and the thermal and energy parts of H\ref{hyp:allo} met at 15\,W \\
    S2 & Tethered, then free flight in a netted arena with motion capture & Identified dead time and lag; speed limit raised from 1 to 3 to 5\,m/s & At each speed: no contact, stopping distances within Eq.~\eqref{eq:dstop}, thresholds recalibrated by Lemma~\ref{lem:conformal} \\
    S3 & Static, then moving foam obstacles & Shield, uncertainty layer and escalation ladder on real depth & Collision-free rate and spurious-fallback rate at target; no silent stall \\
    S4 & Outdoor sparse, then dense forest with RTK-GNSS & Full missions with an offboard cortex and link loss & Success and timeout rates inside the intervals predicted from S0 \\
    S5 & Consolidation from field episodes & Offline replay of S2--S4 episodes; promotion only after simulation regression & H\ref{hyp:swr} met on real episodes; rollback verified \\
    \bottomrule
  \end{tabularx}
  \label{tab:ladder}
\end{table}

\section{Limitations and Future Work}
\label{sec:limits}

\paragraph{No empirical validation.}
The paper specifies and analyzes; it does not measure. The only executed components are those of VPA and Aero-VPA, whose own evidence is preliminary: simulation only, single training seeds, 40.0\% on LIBERO-10 and 52.2\% shielded success in forests. The architecture inherits those limits until the protocol of Section~\ref{sec:eval} is run. The copycat remedies deserve particular caution, because four plausible recipes have already failed on this exact system.

\paragraph{Conditional statements.}
Each proposition holds under assumptions that can fail in practice. Proposition~\ref{prop:compose} needs encoder regularity, which occlusion and object symmetry violate and which neither VICReg nor the regularizer \eqref{eq:bilip} guarantees; it also needs coverage of the learner's onset states and a cortex that actually recovers within $C_{\mathrm{rec}}$. Propositions~\ref{prop:thermal} and \ref{prop:speed} rest on first-order thermal and vehicle models and a static obstacle. Lemma~\ref{lem:conformal} is marginal and assumes exchangeability between calibration and deployment. Proposition~\ref{prop:bw} is a necessary condition only. Proposition~\ref{prop:supremacy} is as strong as the shield it is applied to, and the one shield evaluated so far has no formal guarantee, a narrow field of view and no model of moving obstacles. Proposition~\ref{prop:ladder} bounds time, not success: a mission may end in the terminal safe behavior.

\paragraph{Consolidation.}
Skill-gated adapters buy exact non-interference with linear growth in parameters and a selector that must keep discriminating an expanding vocabulary. They cannot improve an existing skill, by design. Merging or distilling adapters into the base model during a deeper consolidation phase, with full regression, is open. Primitive discovery depends on thresholds for surprise and novelty, the rule language admits only linear guards, and a cortex can teach a wrong lesson that passes every gate we specified.

\paragraph{The cortex is a black box here.}
We constrain the planner by a contract and do not model it. The quality of its milestones, the cost and latency of producing goal images, and its failure modes under distribution shift all enter the system through the D-bus. Admission checks bound the damage a bad packet can do to safety, not to task success, and the security of the bus against adversarial packets is not addressed.

\paragraph{Limits of the analogy.}
The mapping is functional. It omits much of what the named structures do: dopaminergic reinforcement learning in the basal ganglia \cite{schultz1997} (our selector is trained by imitation), cerebellar contributions outside motor control, awake hippocampal replay, valuation in the amygdala, and neuromodulators other than norepinephrine. The scaling inversion of Section~\ref{sec:intro} is an observation about substrates and not an argument that robots need cerebellum-sized fast loops.

\paragraph{Scope.}
The analysis covers a single agent in a mostly static world. Contact-rich manipulation, moving obstacles, human interaction and multi-agent coordination need their own shields and their own escalation semantics.

\paragraph{Future work.}
The immediate step is to execute the protocol in the order of Table~\ref{tab:ladder}. Beyond that: reinforcement learning of the selector under the shield, which would complete Doya's three-way division of learning \cite{doya1999}; a formally verified barrier-function shield in place of the map-free one, which would discharge the hypothesis of Proposition~\ref{prop:supremacy}; adapter compression during deep consolidation; learned demand forecasts for the governor in place of the linear estimate \eqref{eq:price}; and instantiations of the same eight-part contract for legged platforms and for digital agents whose fast loop acts on a screen instead of a body.

\paragraph{Conclusion.}
A compact latent predictor with a few-step flow solver removes the memory-bandwidth wall from the control loop, and the published evidence shows that this is not enough. \sysname{} places such a loop inside a complete functional anatomy: a cortex that is invoked by surprise, a hippocampus that turns slow solutions into fast skills without disturbing old ones, a hypothalamus that prices compute, heat and energy into the commanded speed, and an amygdala and brainstem that hold final authority over actuation. The paper contributes the interfaces, the conditions under which the parts compose, and a protocol that can show where the design is wrong.

%Bibliography
\bibliographystyle{unsrt}  
\bibliography{references}  

\clearpage
\appendix
\section{Numerical Verification}
\label{app:verify}

One Python script, \texttt{verify\_brain\_vpa.py}, checks the statements of Sections~\ref{sec:intro}--\ref{sec:ext} that can be tested by computation. It is distributed with this paper as an ancillary file (\texttt{anc/verify\_brain\_vpa.py} in the source package)\iffulllisting{} and listed in Appendix~\ref{app:listing}\fi. The checks are numerical tests of analytic statements under the assumptions stated with them. They are not experiments: no robot, simulator or trained network is involved, and they lend no empirical support to the hypotheses of Section~\ref{sec:eval}.

\subsection{Method}
\label{app:method}

\paragraph{Determinism.}
The script needs only Python and NumPy. Each stochastic check draws from its own generator, \texttt{numpy.random.default\_rng([20261210, $g$, $s$])}; the seed column of Tables~\ref{tab:verifyA} and~\ref{tab:verifyB} gives $g.s$, and a dash marks a check that uses no random numbers. Any row can thus be reproduced on its own, in any order.

\paragraph{Kinds of test.}
Closed forms are compared with an independent numerical evaluation: time integration of the delayed first-order plant for Proposition~\ref{prop:speed}, a first-in-first-out simulation of the memory bus for Proposition~\ref{prop:bw}, a tick-level simulation of the executor for Proposition~\ref{prop:jitter}, and a grid search for Corollary~\ref{cor:density}. Inequalities are tested on random instances and on an instance constructed to attain them, so that a bound which is loose where it is claimed to be tight would be noticed (rows P3-e, P6-b, P8-b). Expectations are estimated by Monte Carlo and accepted within four standard errors of the analytic value. Identities evaluated in floating point are accepted within $10^{-9}$ unless the row states another tolerance.

\paragraph{Controls.}
A check that cannot fail is not evidence. Rows marked \emph{control} drop one assumption and require the conclusion to fail (P3-f to P3-h, L1-8, P8-d, P8-e). Row P3-a also includes a policy that heats exactly at the cap, because with discrete power modes alone a cap that is 20\% too high would go unnoticed.

\paragraph{Coverage.}
The script covers Table~\ref{tab:roofline}, Propositions~\ref{prop:bw}, \ref{prop:thermal}, \ref{prop:speed}, \ref{prop:vicfloor}, \ref{prop:unbiased} and~\ref{prop:jitter}, Lemma~\ref{lem:conformal}, Corollary~\ref{cor:density} and the derived figures of the running text. It does not cover Propositions~\ref{prop:noninterf}, \ref{prop:supremacy} and~\ref{prop:ladder}, which are structural statements without a numerical constant; Proposition~\ref{prop:compose}, whose assumptions concern an expert and a learner that the script does not simulate, so that only the algebra of its corollary is checked; or any figure that the paper cites from another source.

\subsection{Reproduction}
\label{app:repro}

With Python~3 and NumPy installed, run the script from any directory:
\begin{lstlisting}[language={},numbers=none,frame=none,xleftmargin=1em,basicstyle=\fontencoding{T1}\fontfamily{lmtt}\footnotesize\selectfont]
python3 -m pip install numpy
python3 verify_brain_vpa.py    # 58 checks; exit status 0 if all pass
\end{lstlisting}
It prints one line per row of Tables~\ref{tab:verifyA} and~\ref{tab:verifyB}. The values in the tables were produced with Python~3.13.18 and NumPy~2.5.3 on one CPU core in about 20\,s. The verdicts do not depend on the NumPy version, but the last digits of the Monte Carlo entries can, because NumPy does not guarantee identical random streams across releases.

\subsection{Results}
\label{app:results}

All 58 checks pass (Tables~\ref{tab:verifyA} and~\ref{tab:verifyB}). The Monte Carlo values quoted in Section~\ref{sec:vicreg} are the outputs of rows P6-d, P7-b and P7-c. Two results bear on the main text.

\emph{Overlapping cross-fades.} Proposition~\ref{prop:jitter}(i) bounds the slope of one cross-fade. With the values used in Section~\ref{sec:jitter} ($T_d = 33$\,ms, $w = 40$\,ms) successive fades overlap, and the simulated reference then exceeds $L_a + \varepsilon_c/w$, by a factor of up to 1.71 on random chunk sequences (row P8-d) and 1.89 on parallel ramps (row P8-e). The constant $L_a + 3\varepsilon_c/w$ holds in every case tried (row P8-c). Section~\ref{sec:jitter} discusses this case and the condition on $w$ that avoids it; the validity condition~\eqref{eq:validity} is unaffected (rows P8-f and P8-g).

\emph{Counting missed decisions.} Evaluating \eqref{eq:validity} with binary floating point can lose one tolerated miss when the condition holds with equality, because $0.3 - 0.1 - 0.1 < 0.1$ in double precision (row P8-h). An implementation should count in integer time units, as the script does.

\begin{table}[!htbp]
  \caption{Verification summary, part 1: Table~\ref{tab:roofline}, Propositions~\ref{prop:bw} (P1), \ref{prop:thermal} (P3) and~\ref{prop:speed} (P4), and Lemma~\ref{lem:conformal} (L1). The seed $g.s$ selects the generator \texttt{default\_rng([20261210, $g$, $s$])}; a dash marks a deterministic check. In the thermal rows, \emph{gain} is $\gamma_\Theta$ and \emph{limit} is $\Theta_{\max}$; $z$ is the deviation from the bound in standard errors. Entries are as printed by the script.}
  \label{tab:verifyA}
  \centering
  \scriptsize
  \setlength{\tabcolsep}{3.5pt}
  \begin{tabularx}{\textwidth}{@{}l Y l L{3.0cm} L{3.3cm} l@{}}
    \toprule
    ID & Statement checked & Seed & Bound or paper value & Observed & Result \\
    \midrule
T1-a & AR VLA, 3B FP16, N = 4: floor & -- & 353 ms & 352.94 ms & pass \\
T1-b & AR VLA, 3B FP16, N = 64: floor & -- & 5,647 ms & 5647.06 ms & pass \\
T1-c & Flow VLA, 3.0B + 10 x 0.3B: floor & -- & 176 ms & 176.47 ms & pass \\
T1-d & VPA reference, 5 passes: floor & -- & 0.64 ms & 0.6412 ms & pass \\
T1-e & Aero-VPA, 5 passes: floor & -- & 0.64 ms & 0.6382 ms & pass \\
P1-a & fast-loop weight traffic at 50 Hz & -- & 2.18 GB/s, 3.2\% of 68 GB/s & 2.180 GB/s, 3.21\% & pass \\
P1-b & planner passes/s: 3B at 68, 3B at 102, 7B at 270 GB/s & -- & 10.97 / 16.6 / 19.1 & 10.97 / 16.64 / 19.13 & pass \\
P1-c & (i) response time over bytes/BW, 200 random module sets & 1.0 & $\ge$ 1 & min 1.000000 & pass \\
P1-d & (ii) load 0.98 BW: worst response, 40 s run over first 20 s & 1.0 & 1 (bounded) & max 1.000 & pass \\
P1-e & (ii) load 1.02 BW: same ratio; backlog at 40 s over 0.8 s & 1.0 & $>$ 1.5 (grows); $\ge$ 1 & 1.72-1.99; min 1.000 & pass \\
P1-f & planner cap turns Eq. (10) into an equality & 1.0 & residual = 0 & max 1.8e-16 (relative) & pass \\
P3-a & temperature never above the limit, 111600 steps (4 parameter sets, 3 policies) & 2.0 & overshoot $\le$ 1e-9 K & 0.0e+00 K & pass \\
P3-b & temperature never below ambient, same runs & 2.0 & undershoot $\le$ 1e-9 K & 0.0e+00 K & pass \\
P3-c & geometric lower bound on the thermal margin, same runs & 2.0 & slack $\ge$ -1e-9 K & min -5.9e-14 K & pass \\
P3-d & an admissible configuration exists at every step & 2.0 & 0 empty sets & 0 & pass \\
P3-e & heat held at the cap: margin shrinks by the factor 1 - gain & -- & deviation = 0 & 7.1e-15 K & pass \\
P3-f & control: 40 W held, cap ignored & -- & limit is exceeded & +30.0 K & pass \\
P3-g & control: gain at half its lower limit, at ambient & -- & cap below 25.0 W & cap = 12.5 W & pass \\
P3-h & control: governor period 1.5 R C, idle from 60 C & -- & falls below ambient & -12.5 K & pass \\
P4-a & Eq. (23) against integrated dead time and lag, 48 cases & -- & error $\le$ 1e-4 m & max 1.7e-07 m & pass \\
P4-b & speed cap of Eq. (24) solves Eq. (23) for the free distance & -- & residual = 0 & 1.8e-15 m & pass \\
P4-c & simulated stop from the cap at 3.5 m & -- & 2.950 m traveled & 2.9500 m & pass \\
P4-d & caps at 3.5 m / 8 m, reaction time 0.785 s & -- & 2.21 / 4.11 m/s & 2.2069 / 4.1102 & pass \\
P4-e & caps with reaction time 0.53 s & -- & 2.53 / 4.50 m/s & 2.5349 / 4.5009 & pass \\
P4-f & caps with decision age 0.2 s & -- & 2.04 / 3.89 m/s & 2.0359 / 3.8936 & pass \\
L1-1 & false-pass rate, n = 19, level 0.05, k = 1 & 4.0 & $\le$ 0.0500 & 0.0499 (z = -0.3) & pass \\
L1-2 & false-pass rate, n = 57, level 0.07, k = 4 & 4.2 & $\le$ 0.0690 & 0.0689 (z = -0.1) & pass \\
L1-3 & false-pass rate, n = 99, level 0.10, k = 10 & 4.4 & $\le$ 0.1000 & 0.1000 (z = +0.0) & pass \\
L1-4 & false-pass rate, n = 199, level 0.05, k = 10 & 4.6 & $\le$ 0.0500 & 0.0494 (z = -1.2) & pass \\
L1-5 & false-pass rate, n = 500, level 0.02, k = 10 & 4.8 & $\le$ 0.0200 & 0.0199 (z = -0.0) & pass \\
L1-6 & 10 continuous cases (gamma, lognormal): rate against k/(n+1) & -- & $|$z$|$ $\le$ 4 & max $|$z$|$ = 2.09 & pass \\
L1-7 & integer scores with ties, n = 199, level 0.05 & 4.10 & $\le$ 0.0500 & 0.0256 & pass \\
L1-8 & control: test scores scaled by 0.8 (not exchangeable) & 4.11 & exceeds 0.0500 & 0.0957 & pass \\
    \bottomrule
  \end{tabularx}
\end{table}

\newpage
\begin{table}[!t]
  \caption{Verification summary, part 2: Propositions~\ref{prop:vicfloor} (P6), \ref{prop:unbiased} (P7) and~\ref{prop:jitter} (P8), Corollary~\ref{cor:density} (C1) and derived figures of the running text (A1--A5). The \emph{single-fade constant} is $L_a + \varepsilon_c/w$ and the \emph{two-fade constant} is $L_a + 3\varepsilon_c/w$; entries with $\pm$ are a mean and its standard error. Entries are as printed by the script.}
  \label{tab:verifyB}
  \centering
  \scriptsize
  \setlength{\tabcolsep}{3.5pt}
  \begin{tabularx}{\textwidth}{@{}l Y l L{3.0cm} L{3.3cm} l@{}}
    \toprule
    ID & Statement checked & Seed & Bound or paper value & Observed & Result \\
    \midrule
P6-a & floor of Eq. (32) at B = 64, d = 256 & -- & 3.06 & 3.0629 & pass \\
P6-b & tight-frame batch (rank 63, v(Z) = 0) attains the floor & 5.0 & c(Z) = 3.0629 & gap 0.0e+00 & pass \\
P6-c & c(Z) - floor: 100 random, 100 perturbed tight batches & 5.0 & $\ge$ 0 & min 9.58, min 8.0e-04 & pass \\
P6-d & mean of c(Z), identity covariance, 2,000 batches & 5.1 & (d-1)/(B-1) = 4.0476 & 4.050 $\pm$ 0.002 & pass \\
P7-a & mean of the split estimator, same batches & 5.1 & 0 & +0.0005 $\pm$ 0.0010 & pass \\
P7-b & correlated Gaussian: mean of the split estimator, 2,000 batches & 5.2 & true penalty 0.6257 & 0.6248 $\pm$ 0.0019 & pass \\
P7-c & correlated Gaussian: mean of c(Z), same batches & 5.2 & Wishart value 4.683 & 4.681 $\pm$ 0.003 & pass \\
P7-d & correlated uniform sources: mean of the split estimator & 5.3 & true penalty 0.6257 & 0.6266 $\pm$ 0.0018 & pass \\
P7-e & edge: B = 4 and B = 5 at d = 8, 200,000 batches each & 5.4 & true penalty 2.604 & 2.573 $\pm$ 0.021; 2.624 $\pm$ 0.016 & pass \\
P7-f & rank of the queue covariance, Q = 4 and Q = 5 & 5.5 & 255 and 256 & 255 and 256 & pass \\
P7-g & 8 groups of 32 in a rank-63 batch with v(Z) = 0 & 5.6 & within-group covariances = 0 & largest 4.3e-16 & pass \\
P8-a & (i) single fades, 200 random sequences: slope / single-fade constant & 6.0 & $\le$ 1 & max 0.935 & pass \\
P8-b & (i) parallel ramps: slope / single-fade constant & -- & 1 (attained) & 1.000000 & pass \\
P8-c & overlapping fades, 200 random sequences: slope / two-fade constant & 6.1 & $\le$ 1 & max 0.681 (710 overlaps) & pass \\
P8-d & control: same sequences, slope / single-fade constant & 6.1 & exceeds 1 & max 1.711 & pass \\
P8-e & control: overlapping ramps, arrivals 33 / 1 ms apart, same ratio & -- & 1.890 / 2.496 predicted & 1.890 / 2.496 & pass \\
P8-f & (ii) misses tolerated at 33 / 50 ms periods: Eq. (36); simulation & -- & 6 / 3 & 6 / 3; 6 / 3 & pass \\
P8-g & (ii) 600 random age and burst draws within the tolerance & 6.2 & 0 undefined reads & 0 & pass \\
P8-h & edge: Eq. (36) with equality, 0.3 = 2 x 0.05 + 0.1 + 0.1 s & -- & 1 miss tolerated & 1 (float floor gives 0) & pass \\
C1 & Corollary 1: grid minimum against closed form, 200 draws & 7.0 & relative gap = 0 & max 2.2e-16 & pass \\
A1 & missions per arm, 52.2\% vs 67.2\% & -- & about 167 & 166.7 & pass \\
A2 & rank-8 adapter: size, share of 18.13M, extra traffic & -- & 0.25M, 1.4\%, $<$ 2\% & 251296, 1.39\%, 1.84\% & pass \\
A3 & FP16 latent log at 50 Hz & -- & 92 MB/h & 92.16 MB/h & pass \\
A4 & 22M encoder: weight traffic, floor at 68 GB/s & -- & 65.4 MB, 0.96 ms & 65.36 MB, 0.961 ms & pass \\
A5 & shares: cortex, cerebellum, Helix S1, 7B planner + VPA & -- & 19\%, 80\%, 1.1\%, 99.74\% & 18.6\%, 80.2\%, 1.13\%, 99.740\% & pass \\
    \bottomrule
  \end{tabularx}
\end{table}

\iffulllisting
\raggedbottom
\subsection{Verification script}
\label{app:listing}

\begin{lstlisting}
#!/usr/bin/env python3
"""Numerical checks for the Brain-VPA paper (Appendix A).

    python3 verify_brain_vpa.py

Prints one line per check and exits with status 1 if any check fails. Requires NumPy;
tested with Python 3.13 and NumPy 2.5. A randomized check draws from
numpy.random.default_rng([SEED, g, s]), where g.s is the entry in the seed column, so
each row can be reproduced on its own.
"""
import math
import platform
import sys
from dataclasses import dataclass

import numpy as np

SEED = 20261210
SE_TOL = 4.0    # Monte Carlo estimates must lie within this many standard errors
TOL = 1e-9      # tolerance for identities evaluated in floating point
GB, MB = 1e9, 1e6


@dataclass
class Result:
    id: str
    statement: str
    seed: str
    expected: str
    observed: str
    passed: bool


RESULTS = []


def rng_for(group, stream=0):
    return np.random.default_rng([SEED, group, stream])


def require(cond, msg):
    """Like assert, but also active under python -O."""
    if not cond:
        raise AssertionError(msg)


def record(rid, statement, seed, expected, observed, passed):
    seed = "--" if seed is None else f"{seed[0]}.{seed[1]}"
    RESULTS.append(Result(rid, statement, seed, expected, observed, bool(passed)))


def mean_se(x):
    x = np.asarray(x, dtype=float)
    return float(x.mean()), float(x.std(ddof=1) / math.sqrt(x.size))


# ---------------------------------------------------------------------------
# Table 1 and Proposition 1: weight-streaming floors, bus schedulability
# ---------------------------------------------------------------------------
BW_NANO, BW_SUPER, BW_THOR = 68 * GB, 102 * GB, 270 * GB   # sustained bytes/s
FP16 = 2                                                   # bytes per parameter
VPA = dict(E=11.12e6, sel=0.79e6, P=2.79e6, v=3.55e6)      # parameters per module
AERO = dict(E=11.17e6, sel=0.67e6, P=2.72e6, v=3.57e6)
K_EULER = 2


def reads_per_decision(m, K=K_EULER, encoder=None):
    """Parameters read per decision: encoder, selector, predictor and K solver passes."""
    return (m["E"] if encoder is None else encoder) + m["sel"] + m["P"] + K * m["v"]


def fifo_bus(rates, sizes, bw, horizon):
    """Serve periodic transfers, all first released at t = 0, in arrival order on a bus
    of bandwidth bw. Returns release times, transfer sizes and completion times."""
    rel, size = [], []
    for f, b in zip(rates, sizes):
        r = np.arange(0.0, horizon, 1.0 / f)
        rel.append(r)
        size.append(np.full(r.size, b))
    rel, size = np.concatenate(rel), np.concatenate(size)
    order = np.argsort(rel, kind="stable")
    rel, size = rel[order], size[order]
    svc = size / bw
    done = np.cumsum(svc)   # finish_i = max(rel_i, finish_{i-1}) + svc_i
    return rel, size, done + np.maximum.accumulate(rel - (done - svc))


def check_prop1_table1():
    one_pass = 3e9 * FP16                         # 3B-parameter decoder
    f4, f64 = 4 * one_pass / BW_NANO, 64 * one_pass / BW_NANO
    flow_bytes = (3.0e9 + 10 * 0.3e9) * FP16      # pi-0: 3.0B backbone, 10 x 0.3B expert
    f_flow = flow_bytes / BW_NANO
    vpa_bytes = reads_per_decision(VPA) * FP16
    f_vpa = vpa_bytes / BW_NANO
    f_aero = reads_per_decision(AERO) * FP16 / BW_NANO

    record("T1-a", "AR VLA, 3B FP16, N = 4: floor", None, "353 ms", f"{f4 * 1e3:.2f} ms",
           f"{f4 * 1e3:.0f}" == "353")
    record("T1-b", "AR VLA, 3B FP16, N = 64: floor", None, "5,647 ms",
           f"{f64 * 1e3:.2f} ms", f"{f64 * 1e3:.0f}" == "5647")
    record("T1-c", "Flow VLA, 3.0B + 10 x 0.3B: floor", None, "176 ms",
           f"{f_flow * 1e3:.2f} ms", f"{f_flow * 1e3:.0f}" == "176")
    record("T1-d", "VPA reference, 5 passes: floor", None, "0.64 ms",
           f"{f_vpa * 1e3:.4f} ms", f"{f_vpa * 1e3:.2f}" == "0.64")
    record("T1-e", "Aero-VPA, 5 passes: floor", None, "0.64 ms",
           f"{f_aero * 1e3:.4f} ms", f"{f_aero * 1e3:.2f}" == "0.64")

    loop = 50.0 * vpa_bytes                       # fast loop at 50 Hz
    cap_nano = (BW_NANO - loop) / (3e9 * FP16)
    cap_super = (BW_SUPER - loop) / (3e9 * FP16)
    cap_thor = (BW_THOR - loop) / (7e9 * FP16)
    record("P1-a", "fast-loop weight traffic at 50 Hz", None, "2.18 GB/s, 3.2% of 68 GB/s",
           f"{loop / GB:.3f} GB/s, {100 * loop / BW_NANO:.2f}%",
           f"{loop / GB:.2f}" == "2.18" and f"{100 * loop / BW_NANO:.1f}" == "3.2")
    caps = (f"{cap_nano:.2f}", f"{cap_super:.1f}", f"{cap_thor:.1f}")
    record("P1-b", "planner passes/s: 3B at 68, 3B at 102, 7B at 270 GB/s", None,
           "10.97 / 16.6 / 19.1", f"{cap_nano:.2f} / {cap_super:.2f} / {cap_thor:.2f}",
           caps == ("10.97", "16.6", "19.1"))

    # Discrete-event simulation of the bus for random module sets.
    seed = (1, 0)
    rng = rng_for(*seed)
    horizon, sets = 40.0, 200
    worst_floor, worst_cap = math.inf, 0.0
    stable, growth, backlog = [], [], []
    for _ in range(sets):
        n = int(rng.integers(1, 6))
        rates = rng.uniform(5.0, 200.0, n)
        bw = rng.uniform(40 * GB, 300 * GB)
        raw = rng.uniform(1 * MB, 100 * MB, n)
        for load in (0.98, 1.02):
            sizes = raw * load * bw / float(rates @ raw)   # sum_j f_j B_j = load * BW
            rel, size, fin = fifo_bus(rates, sizes, bw, horizon)
            resp = fin - rel
            worst_floor = min(worst_floor, float(np.min(resp / (size / bw))))
            ratio = float(resp.max() / resp[rel < horizon / 2].max())   # 40 s vs first 20 s
            if load < 1:
                busy = float(sizes.sum()) / bw / (1 - load)   # longest busy period
                require(resp.max() <= busy + TOL, "response time above the busy-period bound")
                stable.append(ratio)
                used = float(rates[1:] @ sizes[1:])           # all modules except module 0
                cap = (bw - used) / sizes[0]                  # invocations/s left to module 0
                require(cap >= rates[0], "cap below a rate that was just sustained")
                worst_cap = max(worst_cap, abs(used + cap * sizes[0] - bw) / bw)
                require(used + cap * (1 + 1e-6) * sizes[0] > bw, "rate above the cap fits")
            else:
                growth.append(ratio)
                backlog.append((fin[-1] - horizon) / ((load - 1) * horizon))
    record("P1-c", f"(i) response time over bytes/BW, {sets} random module sets", seed, ">= 1",
           f"min {worst_floor:.6f}", worst_floor >= 1 - 1e-9)
    record("P1-d", "(ii) load 0.98 BW: worst response, 40 s run over first 20 s", seed,
           "1 (bounded)", f"max {max(stable):.3f}", max(stable) <= 1 + 1e-9)
    record("P1-e", "(ii) load 1.02 BW: same ratio; backlog at 40 s over 0.8 s", seed,
           "> 1.5 (grows); >= 1",
           f"{min(growth):.2f}-{max(growth):.2f}; min {min(backlog):.3f}",
           min(growth) > 1.5 and min(backlog) >= 1 - 1e-9)
    record("P1-f", "planner cap turns Eq. (10) into an equality", seed, "residual = 0",
           f"max {worst_cap:.1e} (relative)", worst_cap < 1e-12)


# ---------------------------------------------------------------------------
# Proposition 3: discrete-time thermal barrier
# ---------------------------------------------------------------------------
def thermal_cap(theta, p):
    return (theta - p["amb"]) / p["R"] + p["gamma"] * p["C"] * (p["max"] - theta) / p["Tg"]


def thermal_step(theta, power, p):
    return theta + p["Tg"] / p["C"] * (power - (theta - p["amb"]) / p["R"])


def check_prop3_thermal():
    seed = (2, 0)
    rng = rng_for(*seed)
    base = dict(R=2.0, C=30.0, amb=35.0, max=85.0)           # K/W, J/K, deg C, deg C
    cases = [
        dict(base, Tg=1.0, gamma=0.10, modes=(7.0, 15.0, 25.0, 40.0)),
        dict(base, Tg=1.0, gamma=1.0 / 60.0, modes=(7.0, 15.0, 25.0, 40.0)),  # smallest gamma
        dict(base, Tg=60.0, gamma=1.0, modes=(0.0, 25.0, 40.0)),              # Tg = R C
        dict(base, Tg=60.0, gamma=1.0, modes=(25.0, 40.0)),                   # Pmin at limit
    ]
    over, under, slack, empties, steps = -math.inf, math.inf, math.inf, 0, 0
    for p in cases:
        modes = np.array(p["modes"])
        require(p["Tg"] <= p["R"] * p["C"] + TOL, "needs Tg <= R C")
        require(p["Tg"] / (p["R"] * p["C"]) - TOL <= p["gamma"] <= 1.0, "gamma out of range")
        require(modes.min() <= (p["max"] - p["amb"]) / p["R"] + TOL, "Pmin not sustainable")
        starts = list(np.linspace(p["amb"], p["max"], 11)) + list(
            rng.uniform(p["amb"], p["max"], 20))
        for policy in ("random", "largest", "at cap"):
            for theta0 in starts:
                theta, h0 = theta0, p["max"] - theta0
                over, under = max(over, theta - p["max"]), min(under, theta - p["amb"])
                for t in range(1, 301):
                    cap = thermal_cap(theta, p)
                    ok = modes[modes <= cap + TOL]
                    if ok.size == 0:
                        empties += 1
                        break
                    if policy == "random":
                        power = rng.choice(ok)
                    elif policy == "largest":
                        power = ok.max()
                    else:
                        power = cap
                    theta = thermal_step(theta, power, p)
                    steps += 1
                    over, under = max(over, theta - p["max"]), min(under, theta - p["amb"])
                    slack = min(slack, (p["max"] - theta) - (1 - p["gamma"]) ** t * h0)
    record("P3-a", f"temperature never above the limit, {steps} steps "
           "(4 parameter sets, 3 policies)", seed, "overshoot <= 1e-9 K",
           f"{max(over, 0.0):.1e} K", over <= TOL)
    record("P3-b", "temperature never below ambient, same runs", seed, "undershoot <= 1e-9 K",
           f"{abs(min(under, 0.0)):.1e} K", under >= -TOL)
    record("P3-c", "geometric lower bound on the thermal margin, same runs", seed,
           "slack >= -1e-9 K", f"min {slack:.1e} K", slack >= -TOL)
    record("P3-d", "an admissible configuration exists at every step", seed, "0 empty sets",
           f"{empties}", empties == 0)

    p = cases[0]                    # heating exactly at the cap attains the bound
    theta, dev = 40.0, 0.0
    for _ in range(200):
        h = p["max"] - theta
        theta = thermal_step(theta, thermal_cap(theta, p), p)
        dev = max(dev, abs((p["max"] - theta) - (1 - p["gamma"]) * h))
    record("P3-e", "heat held at the cap: margin shrinks by the factor 1 - gain", None,
           "deviation = 0", f"{dev:.1e} K", dev < TOL)

    # Controls: drop one assumption at a time.
    theta = 60.0
    for _ in range(2000):
        theta = thermal_step(theta, 40.0, p)
    record("P3-f", "control: 40 W held, cap ignored", None, "limit is exceeded",
           f"{theta - p['max']:+.1f} K", theta - p["max"] > 1.0)
    q = dict(base, Tg=1.0, gamma=0.5 / 60.0)
    cap, p_min = thermal_cap(q["amb"], q), (q["max"] - q["amb"]) / q["R"]
    record("P3-g", "control: gain at half its lower limit, at ambient", None,
           f"cap below {p_min:.1f} W", f"cap = {cap:.1f} W", cap < p_min)
    q = dict(base, Tg=90.0, gamma=1.0)
    low = thermal_step(60.0, 0.0, q) - q["amb"]
    record("P3-h", "control: governor period 1.5 R C, idle from 60 C", None,
           "falls below ambient", f"{low:+.1f} K", low < 0)


# ---------------------------------------------------------------------------
# Proposition 4: stopping distance with dead time and first-order lag
# ---------------------------------------------------------------------------
def brake_profile(kind, v0, a_max):
    """Commanded speed as a function of time since braking began, its duration and c_b."""
    if kind == "constant":                       # constant deceleration, c_b = 1/2
        return (lambda s: max(v0 - a_max * s, 0.0)), v0 / a_max, 0.5
    duration = 1.5 * v0 / a_max                  # cubic profile of Aero-VPA, c_b = 3/4

    def cubic(s):
        q = min(max(s / duration, 0.0), 1.0)
        return v0 * (1.0 - 3.0 * q * q + 2.0 * q ** 3)
    return cubic, duration, 0.75


def simulate_stop(v0, t_age, t_dead, t_lag, a_max, kind, dt=1e-3):
    """Distance traveled from speed v0 under T_lag v' = u(t - T_dead) - v."""
    if v0 == 0.0:
        return 0.0
    u, duration, _ = brake_profile(kind, v0, a_max)
    steps = int(math.ceil((t_age + t_dead + duration + 40.0 * t_lag) / dt)) + 1
    decay = math.exp(-dt / t_lag) if t_lag > 0 else 0.0
    x, v = 0.0, v0
    for i in range(steps):
        s = (i + 0.5) * dt - t_age - t_dead      # time since the command reached the plant
        uc = v0 if s <= 0 else u(s)
        if t_lag > 0:                            # exact for an input held over the step
            x += uc * dt + (v - uc) * t_lag * (1.0 - decay)
            v = uc + (v - uc) * decay
        else:
            x += uc * dt
            v = uc
        require(v >= -1e-12, "negative speed")
    return x


def d_stop(v0, t_r, a_max, c_b):
    return v0 * t_r + c_b * v0 * v0 / a_max


def v_max(t_r, free, a_max, c_b):
    return a_max / (2 * c_b) * (-t_r + math.sqrt(t_r * t_r + 4 * c_b * free / a_max))


def check_prop4_speed():
    worst, cases = 0.0, 0
    delays = ((0.045, 0.24, 0.5), (0.2, 0.24, 0.5), (0.0, 0.0, 0.5), (0.045, 0.24, 0.0),
              (0.1, 0.05, 0.05), (0.0, 0.0, 0.0))
    for kind in ("constant", "cubic"):
        c_b = brake_profile(kind, 1.0, 3.0)[2]
        for v0 in (0.0, 0.5, 2.0, 5.0):
            for t_age, t_dead, t_lag in delays:
                sim = simulate_stop(v0, t_age, t_dead, t_lag, 3.0, kind)
                worst = max(worst, abs(sim - d_stop(v0, t_age + t_dead + t_lag, 3.0, c_b)))
                cases += 1
    record("P4-a", f"Eq. (23) against integrated dead time and lag, {cases} cases", None,
           "error <= 1e-4 m", f"max {worst:.1e} m", worst <= 1e-4)

    a_max, c_b, margin = 3.0, 0.75, 0.55         # Aero-VPA
    ranges = (3.5, 8.0)
    t_r = 0.045 + 0.24 + 0.5
    caps = [v_max(t_r, d - margin, a_max, c_b) for d in ranges]
    caps_53 = [v_max(0.53, d - margin, a_max, c_b) for d in ranges]
    caps_slow = [v_max(0.2 + 0.24 + 0.5, d - margin, a_max, c_b) for d in ranges]
    root = max(abs(d_stop(v, t_r, a_max, c_b) - (d - margin)) for v, d in zip(caps, ranges))
    above = min(d_stop(v * (1 + 1e-6), t_r, a_max, c_b) - (d - margin)
                for v, d in zip(caps, ranges))
    record("P4-b", "speed cap of Eq. (24) solves Eq. (23) for the free distance", None,
           "residual = 0", f"{root:.1e} m", root < TOL and above > 0)
    sim = simulate_stop(caps[0], 0.045, 0.24, 0.5, a_max, "cubic")
    record("P4-c", "simulated stop from the cap at 3.5 m", None, "2.950 m traveled",
           f"{sim:.4f} m", abs(sim - (3.5 - margin)) < 1e-4)

    def pair(v, digits=2):
        return f"{v[0]:.{digits}f} / {v[1]:.{digits}f}"
    record("P4-d", "caps at 3.5 m / 8 m, reaction time 0.785 s", None, "2.21 / 4.11 m/s",
           pair(caps, 4), pair(caps) == "2.21 / 4.11")
    record("P4-e", "caps with reaction time 0.53 s", None, "2.53 / 4.50 m/s",
           pair(caps_53, 4), pair(caps_53) == "2.53 / 4.50")
    record("P4-f", "caps with decision age 0.2 s", None, "2.04 / 3.89 m/s",
           pair(caps_slow, 4), pair(caps_slow) == "2.04 / 3.89")
    over = [b - a for a, b in zip(caps, caps_53)]
    require((f"{over[0]:.1f}", f"{over[1]:.1f}") == ("0.3", "0.4"), "overestimate not 0.3-0.4")


# ---------------------------------------------------------------------------
# Lemma 1: split-conformal control of the false-pass rate
# ---------------------------------------------------------------------------
def conformal_threshold(scores, eps):
    """k-th smallest calibration score, k = floor(eps (n + 1)); needs k >= 1."""
    n = scores.shape[-1]
    k = int(math.floor(eps * (n + 1) + 1e-12))
    if k < 1:
        raise ValueError("need eps * (n + 1) >= 1")
    return np.partition(scores, k - 1, axis=-1)[..., k - 1], k


def false_pass_rate(rng, draw, n, eps, trials, shift=1.0, chunk=20000):
    """Fraction of trials in which a fresh negative scores strictly below the threshold."""
    hits, done, k = 0, 0, None
    while done < trials:
        m = min(chunk, trials - done)
        s = draw(rng, (m, n + 1))
        tau, k = conformal_threshold(s[:, :n], eps)
        hits += int(np.sum(shift * s[:, n] < tau))
        done += m
    return hits / trials, k


def check_lemma1_conformal():
    trials = 200000

    def gamma(r, size):
        return r.gamma(4.0, 1.0, size)

    def lognormal(r, size):
        return r.lognormal(0.0, 1.0, size)

    def ties(r, size):
        return r.integers(0, 21, size).astype(float)

    worst_z = 0.0
    grid = ((19, 0.05), (57, 0.07), (99, 0.10), (199, 0.05), (500, 0.02))
    for i, (n, eps) in enumerate(grid):
        for j, (name, draw) in enumerate((("gamma", gamma), ("lognormal", lognormal))):
            seed = (4, 2 * i + j)
            rate, k = false_pass_rate(rng_for(*seed), draw, n, eps, trials)
            bound = k / (n + 1)
            z = (rate - bound) / math.sqrt(bound * (1 - bound) / trials)
            worst_z = max(worst_z, abs(z))
            require(bound <= eps + 1e-12, "k / (n + 1) exceeds eps")
            if name == "gamma":     # continuous scores attain the bound
                record(f"L1-{i + 1}", f"false-pass rate, n = {n}, level {eps:.2f}, k = {k}",
                       seed, f"<= {bound:.4f}", f"{rate:.4f} (z = {z:+.1f})",
                       abs(z) <= SE_TOL)
    record("L1-6", "10 continuous cases (gamma, lognormal): rate against k/(n+1)", None,
           f"|z| <= {SE_TOL:.0f}", f"max |z| = {worst_z:.2f}", worst_z <= SE_TOL)
    seed = (4, 10)
    rate, k = false_pass_rate(rng_for(*seed), ties, 199, 0.05, trials)
    bound = k / 200
    record("L1-7", "integer scores with ties, n = 199, level 0.05", seed, f"<= {bound:.4f}",
           f"{rate:.4f}", rate <= bound + SE_TOL * math.sqrt(bound * (1 - bound) / trials))
    seed = (4, 11)
    rate, _ = false_pass_rate(rng_for(*seed), gamma, 199, 0.05, trials, shift=0.8)
    record("L1-8", "control: test scores scaled by 0.8 (not exchangeable)", seed,
           "exceeds 0.0500", f"{rate:.4f}", rate > 0.05)
    try:
        conformal_threshold(np.zeros((1, 10)), 0.05)
    except ValueError:
        pass
    else:
        raise AssertionError("k = 0 was not rejected")


# ---------------------------------------------------------------------------
# Propositions 6 and 7: mini-batch VICReg floor, split-batch estimator
# ---------------------------------------------------------------------------
D_LAT, BATCH, GAMMA_V, EPS_V = 256, 64, 1.0, 1e-4


def batch_cov(z):
    zc = z - z.mean(axis=0)
    return zc.T @ zc / (z.shape[0] - 1)


def v_term(c):
    return float(np.mean(np.maximum(0.0, GAMMA_V - np.sqrt(np.diag(c) + EPS_V))))


def c_term(c):
    return float((np.sum(c * c) - np.sum(np.diag(c) ** 2)) / c.shape[0])


def c_split(z):
    half = z.shape[0] // 2
    a, b = batch_cov(z[:half]), batch_cov(z[half:])
    return float((np.sum(a * b) - np.sum(np.diag(a) * np.diag(b))) / z.shape[1])


def c_split_many(z):
    """c_split for a stack of batches of shape (N, B, d)."""
    half = z.shape[1] // 2

    def cov(x):
        xc = x - x.mean(axis=1, keepdims=True)
        return np.einsum("nbi,nbj->nij", xc, xc) / (x.shape[1] - 1)
    prod = cov(z[:, :half]) * cov(z[:, half:])
    return (prod.sum(axis=(1, 2)) - np.einsum("nii->n", prod)) / z.shape[2]


def lift_variances(z, s2):
    """Rescale every column with batch variance below s2 so that v(Z) = 0."""
    return z * np.sqrt(np.maximum(s2 / np.diag(batch_cov(z)), 1.0))


def check_prop6_prop7_vicreg():
    d, b = D_LAT, BATCH
    rho, s2 = b - 1, GAMMA_V ** 2 - EPS_V
    floor = s2 ** 2 * (d - rho) / rho
    record("P6-a", "floor of Eq. (32) at B = 64, d = 256", None, "3.06", f"{floor:.4f}",
           f"{floor:.2f}" == "3.06")

    # A batch whose covariance is an equal-norm tight frame attains the floor.
    seed = (5, 0)
    rng = rng_for(*seed)
    j = np.arange(d)
    cols = [np.full(d, 1.0 / math.sqrt(d))]
    for m in range(1, (rho - 1) // 2 + 1):
        cols += [math.sqrt(2.0 / d) * np.cos(2 * math.pi * m * j / d),
                 math.sqrt(2.0 / d) * np.sin(2 * math.pi * m * j / d)]
    frame = np.column_stack(cols)                 # d x rho, orthonormal columns
    require(frame.shape == (d, rho), "frame shape")
    require(np.allclose(frame.T @ frame, np.eye(rho), atol=1e-12), "frame not orthonormal")
    q, _ = np.linalg.qr(np.column_stack([np.ones(b), rng.standard_normal((b, b - 1))]))
    u = q[:, 1:]                                  # orthonormal basis of centered vectors
    tight = math.sqrt(b - 1) * math.sqrt(s2 * d / rho) * u @ frame.T
    c = batch_cov(tight)
    require(np.linalg.matrix_rank(c) == rho and v_term(c) <= 1e-12, "tight batch")
    gap = abs(c_term(c) - floor)
    record("P6-b", "tight-frame batch (rank 63, v(Z) = 0) attains the floor", seed,
           f"c(Z) = {floor:.4f}", f"gap {gap:.1e}", gap < TOL)

    # Random batches and perturbed tight batches with v(Z) = 0 stay above the floor.
    lowest_random, lowest_near = math.inf, math.inf
    for _ in range(100):
        z = lift_variances(rng.standard_normal((b, d)) * rng.uniform(0.5, 2.0, d), s2)
        require(v_term(batch_cov(z)) <= 1e-12, "variance hinge active")
        lowest_random = min(lowest_random, c_term(batch_cov(z)) - floor)
    for i in range(100):
        z = tight + 10 ** rng.uniform(-3, -1) * rng.standard_normal((b, d))
        if i % 2:
            z = z * rng.uniform(1.0, 1.5, d)
        z = lift_variances(z, s2)
        require(v_term(batch_cov(z)) <= 1e-12, "variance hinge active")
        lowest_near = min(lowest_near, c_term(batch_cov(z)) - floor)
    record("P6-c", "c(Z) - floor: 100 random, 100 perturbed tight batches", seed, ">= 0",
           f"min {lowest_random:.2f}, min {lowest_near:.1e}",
           lowest_random >= -TOL and lowest_near >= -TOL)

    # Isotropic Gaussian population: E[c(Z)] = (d - 1)/(B - 1), split estimator unbiased.
    seed = (5, 1)
    rng = rng_for(*seed)
    n_mc = 2000
    theory = (d - 1) / (b - 1)
    plain, split = [], []
    for _ in range(n_mc):
        z = rng.standard_normal((b, d))
        plain.append(c_term(batch_cov(z)))
        split.append(c_split(z))
    m, se = mean_se(plain)
    record("P6-d", "mean of c(Z), identity covariance, 2,000 batches", seed,
           f"(d-1)/(B-1) = {theory:.4f}", f"{m:.3f} +/- {se:.3f}",
           abs(m - theory) <= SE_TOL * se and f"{theory:.2f}" == "4.05")
    ms, ses = mean_se(split)
    record("P7-a", "mean of the split estimator, same batches", seed, "0",
           f"{ms:+.4f} +/- {ses:.4f}", abs(ms) <= SE_TOL * ses)

    # Correlated Gaussian population.
    seed = (5, 2)
    rng = rng_for(*seed)
    mix = np.eye(d) + 0.05 * rng.standard_normal((d, d))
    mix = mix / np.sqrt(np.sum(mix * mix, axis=1))[:, None]   # unit variances
    sigma = mix @ mix.T
    true = (np.sum(sigma * sigma) - d) / d
    biased = true * (1 + 1 / (b - 1)) + (d - 1) / (b - 1)     # Wishart second moments
    plain, split = [], []
    for _ in range(n_mc):
        z = rng.standard_normal((b, d)) @ mix.T
        plain.append(c_term(batch_cov(z)))
        split.append(c_split(z))
    ms, ses = mean_se(split)
    m, se = mean_se(plain)
    record("P7-b", "correlated Gaussian: mean of the split estimator, 2,000 batches", seed,
           f"true penalty {true:.4f}", f"{ms:.4f} +/- {ses:.4f}",
           abs(ms - true) <= SE_TOL * ses)
    record("P7-c", "correlated Gaussian: mean of c(Z), same batches", seed,
           f"Wishart value {biased:.3f}", f"{m:.3f} +/- {se:.3f}",
           abs(m - biased) <= SE_TOL * se and m - true > 3.0)

    # Non-Gaussian sources, and the smallest batches that can be split.
    seed = (5, 3)
    rng = rng_for(*seed)
    split = [c_split((rng.uniform(-1, 1, (b, d)) * math.sqrt(3.0)) @ mix.T)
             for _ in range(n_mc)]
    ms, ses = mean_se(split)
    record("P7-d", "correlated uniform sources: mean of the split estimator", seed,
           f"true penalty {true:.4f}", f"{ms:.4f} +/- {ses:.4f}",
           abs(ms - true) <= SE_TOL * ses)
    seed = (5, 4)
    rng = rng_for(*seed)
    small = np.eye(8) + 0.3 * rng.standard_normal((8, 8))
    sig8 = small @ small.T
    true8 = (np.sum(sig8 * sig8) - np.sum(np.diag(sig8) ** 2)) / 8
    shown, ok = [], True
    for size in (4, 5):                           # halves of 2 + 2 and 2 + 3 samples
        est = c_split_many(rng.standard_normal((200000, size, 8)) @ small.T)
        ms, ses = mean_se(est)
        shown.append(f"{ms:.3f} +/- {ses:.3f}")
        ok = ok and abs(ms - true8) <= SE_TOL * ses
    record("P7-e", "edge: B = 4 and B = 5 at d = 8, 200,000 batches each", seed,
           f"true penalty {true8:.3f}", "; ".join(shown), ok)

    # Remedy (V-b): a queue of Q batches has full rank from Q = ceil((d + 1)/B) on.
    seed = (5, 5)
    rng = rng_for(*seed)
    q_min = math.ceil((d + 1) / b)
    ranks = [int(np.linalg.matrix_rank(batch_cov(rng.standard_normal((n * b, d)))))
             for n in (q_min - 1, q_min)]
    record("P7-f", f"rank of the queue covariance, Q = {q_min - 1} and Q = {q_min}", seed,
           f"{(q_min - 1) * b - 1} and {d}", f"{ranks[0]} and {ranks[1]}",
           ranks == [(q_min - 1) * b - 1, d] and q_min == 5)

    # Remedy (V-c): eight groups of 32 can be decorrelated exactly in a rank-63 batch.
    seed = (5, 6)
    rng = rng_for(*seed)
    groups, size = 8, 32
    require(groups * size == d and size <= rho, "group layout")
    z = np.zeros((b, d))
    for g in range(groups):
        basis, _ = np.linalg.qr(rng.standard_normal((rho, size)))
        z[:, g * size:(g + 1) * size] = math.sqrt(b - 1) * math.sqrt(s2) * u @ basis
    c = batch_cov(z)
    within = 0.0
    for g in range(groups):
        blk = c[g * size:(g + 1) * size, g * size:(g + 1) * size]
        within = max(within, float(np.max(np.abs(blk - np.diag(np.diag(blk))))))
    record("P7-g", f"8 groups of 32 in a rank-{np.linalg.matrix_rank(c)} batch with v(Z) = 0",
           seed, "within-group covariances = 0", f"largest {within:.1e}",
           within < TOL and v_term(c) <= 1e-12)


# ---------------------------------------------------------------------------
# Proposition 8: cross-fade slope and missed-decision tolerance
# Times are integer microseconds.
# ---------------------------------------------------------------------------
US = 1e-6


def blend_weights(t, arrivals, fade):
    """Weight of each chunk in the running reference r <- (1 - lam) r + lam a_new.
    Rows are chunks in order of arrival, columns are the times t."""
    lam = np.clip((t[None, :] - arrivals[:, None]) / fade, 0.0, 1.0)
    lam[0] = (t >= arrivals[0]).astype(float)     # nothing to fade from at the start
    keep = np.cumprod((1.0 - lam)[::-1], axis=0)[::-1]   # prod over l >= i of (1 - lam_l)
    w = lam.copy()
    w[:-1] *= keep[1:]
    require(np.allclose(w.sum(axis=0), 1.0, atol=1e-12), "blend weights do not sum to one")
    return w


def schedule(period, ages, first_miss=0, n_miss=0):
    """Capture and arrival times of the chunks delivered when n_miss decisions drop."""
    k = np.arange(ages.size)
    kept = (k < first_miss) | (k >= first_miss + n_miss)
    obs = k[kept] * period
    arrivals = obs + ages[kept]
    require(np.all(np.diff(arrivals) > 0), "chunks out of order")
    return obs, arrivals


def reads_undefined(obs, arrivals, fade, horizon, tick=250):
    """True if the executor reads some chunk beyond its horizon at one of its ticks."""
    t = np.arange(arrivals[0], arrivals[-1] + fade + 1, tick)
    w = blend_weights(t, arrivals, fade)
    return bool(np.any((w > 0) & (t[None, :] - obs[:, None] > horizon)))


def misses_tolerated(horizon, age, fade, period):
    """Largest n with horizon >= (n + 1) period + age + fade, in integer arithmetic."""
    return (horizon - age - fade) // period - 1


def random_chunks(rng, obs, knots, spacing, lip, dim, jump):
    """Piecewise-linear chunks with slope norm <= lip. Chunk k starts within `jump` of
    chunk k - 1 evaluated at the capture time of chunk k."""
    chunks = []
    for i, t0 in enumerate(obs):
        times = t0 + spacing * np.arange(knots)
        if i == 0:
            start = rng.standard_normal(dim)
        else:
            pt, pv = chunks[-1]
            start = np.array([np.interp(t0, pt, pv[:, c]) for c in range(dim)])
            off = rng.standard_normal(dim)
            start = start + off * rng.uniform(0.0, jump) / np.linalg.norm(off)
        steps = rng.standard_normal((knots - 1, dim))
        steps *= (rng.uniform(0.0, lip * spacing * US, (knots - 1, 1))
                  / np.linalg.norm(steps, axis=1, keepdims=True))
        chunks.append((times, np.vstack([start, start + np.cumsum(steps, axis=0)])))
    return chunks


def blended_slope(chunks, arrivals, fade, tick=100):
    """Largest finite-difference slope of the running reference, and the measured eps_c."""
    t = np.arange(arrivals[0], arrivals[-1] + fade + 1, tick)
    w = blend_weights(t, arrivals, fade)
    dim = chunks[0][1].shape[1]
    vals = [np.column_stack([np.interp(t, ct, cv[:, c]) for c in range(dim)])
            for ct, cv in chunks]
    ref = sum(w[i][:, None] * vals[i] for i in range(len(chunks)))
    for i, (ct, _) in enumerate(chunks):
        require(not np.any((w[i] > 0) & (t > ct[-1])), "chunk read beyond its horizon")
    eps_c = 0.0
    for i in range(len(chunks) - 1):
        both = (t >= chunks[i + 1][0][0]) & (t <= chunks[i][0][-1])
        gap = np.linalg.norm(vals[i + 1][both] - vals[i][both], axis=1)
        eps_c = max(eps_c, float(np.max(gap)))
    slope = float(np.max(np.linalg.norm(np.diff(ref, axis=0), axis=1)) / (tick * US))
    return slope, eps_c


def ramps(obs, knots, spacing, lip, eps):
    """Parallel ramps lip * t + i * eps: consecutive chunks differ by exactly eps."""
    out = []
    for i, t0 in enumerate(obs):
        times = t0 + spacing * np.arange(knots)
        out.append((times, (lip * times * US + i * eps)[:, None]))
    return out


def check_prop8_jitter():
    knots, spacing, fade, horizon = 17, 20000, 40000, 320000   # H = 16 steps of 20 ms
    lip, dim = 2.0, 4

    # (i) One fade at a time: T_d = 50 ms, ages 20-30 ms, arrivals at least w apart.
    seed = (6, 0)
    rng = rng_for(*seed)
    worst = 0.0
    for _ in range(200):
        obs, arr = schedule(50000, rng.integers(20, 31, 6) * 1000)
        require(np.min(np.diff(arr)) >= fade, "fades overlap")
        slope, eps_c = blended_slope(random_chunks(rng, obs, knots, spacing, lip, dim, 0.3),
                                     arr, fade)
        worst = max(worst, slope / (lip + eps_c / (fade * US)))
    record("P8-a", "(i) single fades, 200 random sequences: slope / single-fade constant",
           seed, "<= 1", f"max {worst:.3f}", worst <= 1 + TOL)
    obs, arr = schedule(50000, np.full(2, 45000))
    slope, eps_c = blended_slope(ramps(obs, knots, spacing, lip, 0.25), arr, fade)
    ratio = slope / (lip + eps_c / (fade * US))
    record("P8-b", "(i) parallel ramps: slope / single-fade constant", None,
           "1 (attained)", f"{ratio:.6f}", abs(ratio - 1) < 1e-6)

    # Overlapping fades: T_d = 33 ms < w = 40 ms, ages 20-45 ms, at most two fades active.
    seed = (6, 1)
    rng = rng_for(*seed)
    worst3, worst1, overlaps = 0.0, 0.0, 0
    for _ in range(200):
        obs, arr = schedule(33000, rng.integers(20, 46, 6) * 1000)
        require(np.min(arr[2:] - arr[:-2]) >= fade, "more than two fades active")
        overlaps += int(np.sum(np.diff(arr) < fade))
        slope, eps_c = blended_slope(random_chunks(rng, obs, knots, spacing, lip, dim, 0.3),
                                     arr, fade)
        worst3 = max(worst3, slope / (lip + 3 * eps_c / (fade * US)))
        worst1 = max(worst1, slope / (lip + eps_c / (fade * US)))
    record("P8-c", "overlapping fades, 200 random sequences: slope / two-fade constant", seed,
           "<= 1", f"max {worst3:.3f} ({overlaps} overlaps)", worst3 <= 1 + TOL)
    record("P8-d", "control: same sequences, slope / single-fade constant", seed,
           "exceeds 1", f"max {worst1:.3f}", worst1 > 1)
    shown, ok = [], True
    for last_age, gap in ((45000, 33000), (13000, 1000)):     # arrivals 33 ms and 1 ms apart
        obs, arr = schedule(33000, np.array([45000, 45000, last_age]))
        require(arr[2] - arr[1] == gap, "arrival spacing")
        slope, eps_c = blended_slope(ramps(obs, knots, spacing, lip, 0.25), arr, fade, tick=10)
        single = lip + eps_c / (fade * US)
        predicted = lip + (3 - gap / fade) * eps_c / (fade * US)
        shown.append((predicted / single, slope / single))
        ok = ok and slope > single and abs(slope - predicted) / predicted < 2e-3
        ok = ok and slope <= lip + 3 * eps_c / (fade * US)
    record("P8-e", "control: overlapping ramps, arrivals 33 / 1 ms apart, same ratio", None,
           f"{shown[0][0]:.3f} / {shown[1][0]:.3f} predicted",
           f"{shown[0][1]:.3f} / {shown[1][1]:.3f}", ok)

    # (ii) Missed decisions with Aero-VPA's values: H Delta = 0.32 s, w = 40 ms, age <= 45 ms.
    seed = (6, 2)
    rng = rng_for(*seed)
    age_max, n_dec, found, draws, bad = 45000, 16, {}, 0, 0
    for period in (33000, 50000):
        n_formula = misses_tolerated(horizon, age_max, fade, period)
        ages = np.full(n_dec, age_max)
        clean = [n for n in range(10)
                 if not reads_undefined(*schedule(period, ages, 2, n), fade, horizon)]
        require(clean == list(range(max(clean) + 1)), "tolerance not monotone in n")
        found[period] = (n_formula, max(clean))
        for _ in range(300):                      # shorter ages, any burst position
            ages = rng.integers(20, 46, n_dec) * 1000
            n, first = int(rng.integers(0, n_formula + 1)), int(rng.integers(1, 5))
            bad += int(reads_undefined(*schedule(period, ages, first, n), fade, horizon))
            draws += 1
    record("P8-f", "(ii) misses tolerated at 33 / 50 ms periods: Eq. (36); simulation", None,
           "6 / 3", f"{found[33000][0]} / {found[50000][0]}; "
           f"{found[33000][1]} / {found[50000][1]}",
           found[33000] == (6, 6) and found[50000] == (3, 3))
    record("P8-g", f"(ii) {draws} random age and burst draws within the tolerance", seed,
           "0 undefined reads", f"{bad}", bad == 0)

    # Eq. (36) at equality; a floating-point floor of (0.3 - 0.1 - 0.1)/0.05 loses a miss.
    exact = misses_tolerated(300000, 100000, 100000, 50000)
    naive = math.floor((0.3 - 0.1 - 0.1) / 0.05) - 1
    obs, arr = schedule(50000, np.full(8, 100000), 2, exact)
    edge_ok = not reads_undefined(obs, arr, 100000, 300000)
    obs, arr = schedule(50000, np.full(8, 100000), 2, exact + 1)
    record("P8-h", "edge: Eq. (36) with equality, 0.3 = 2 x 0.05 + 0.1 + 0.1 s", None,
           "1 miss tolerated", f"{exact} (float floor gives {naive})",
           exact == 1 and edge_ok and reads_undefined(obs, arr, 100000, 300000))


# ---------------------------------------------------------------------------
# Corollary 1 and other derived figures
# ---------------------------------------------------------------------------
def check_derived_figures():
    # Corollary 1: minimizer of eps T^2 / M + eps T C_rec + 2 M L_V r.
    seed = (7, 0)
    rng = rng_for(*seed)
    worst = 0.0
    for _ in range(200):
        t, eps = rng.uniform(100, 2000), 10 ** rng.uniform(-4, -2)
        lv, r, crec = rng.uniform(0.1, 5.0), 10 ** rng.uniform(-3, -1), rng.uniform(0, 100)
        m_star = t * math.sqrt(eps / (2 * lv * r))
        closed = 2 * t * math.sqrt(2 * eps * lv * r) + eps * t * crec
        grid = m_star * np.exp(np.linspace(-2, 2, 4001))
        vals = eps * t * t / grid + eps * t * crec + 2 * grid * lv * r
        at_star = eps * t * t / m_star + eps * t * crec + 2 * m_star * lv * r
        require(np.all(vals >= closed * (1 - 1e-12)), "closed form is not the minimum")
        worst = max(worst, abs(vals.min() - closed) / closed, abs(at_star - closed) / closed)
    record("C1", "Corollary 1: grid minimum against closed form, 200 draws", seed,
           "relative gap = 0", f"max {worst:.1e}", worst < TOL)

    # Missions per arm to detect 52.2% -> 67.2% (two-sided 0.05, power 0.80, unpaired).
    p1, p2, za, zb = 0.522, 0.672, 1.959964, 0.841621
    pbar = (p1 + p2) / 2
    n = (za * math.sqrt(2 * pbar * (1 - pbar))
         + zb * math.sqrt(p1 * (1 - p1) + p2 * (1 - p2))) ** 2 / (p1 - p2) ** 2
    record("A1", "missions per arm, 52.2% vs 67.2%", None, "about 167", f"{n:.1f}",
           math.ceil(n) == 167)

    # Rank-8 adapter: 4 solver blocks of width 256 (4 attention and 2 MLP matrices, 4x
    # expansion) and 5 predictor heads with layers 292-512-512-256.
    r = 8
    solver = 4 * (4 * r * (256 + 256) + 2 * r * (256 + 1024))
    heads = 5 * (r * (292 + 512) + r * (512 + 512) + r * (512 + 256))
    total, extra = solver + heads, (K_EULER * solver + heads) / reads_per_decision(AERO)
    share = 100 * total / sum(AERO.values())
    record("A2", "rank-8 adapter: size, share of 18.13M, extra traffic", None,
           "0.25M, 1.4%, < 2%", f"{total}, {share:.2f}%, {100 * extra:.2f}%",
           f"{total / 1e6:.2f}" == "0.25" and f"{share:.1f}" == "1.4" and extra < 0.02)

    mb_hour = FP16 * D_LAT * 50 * 3600 / MB
    vit_bytes = reads_per_decision(VPA, encoder=22e6) * FP16
    vit_ms = vit_bytes / BW_NANO * 1e3
    shares = (100 * 16 / 86, 100 * 69 / 86, 100 * 80e6 / (7e9 + 80e6),
              100 * 7e9 / (7e9 + sum(VPA.values())))
    record("A3", "FP16 latent log at 50 Hz", None, "92 MB/h", f"{mb_hour:.2f} MB/h",
           f"{mb_hour:.0f}" == "92")
    record("A4", "22M encoder: weight traffic, floor at 68 GB/s", None, "65.4 MB, 0.96 ms",
           f"{vit_bytes / MB:.2f} MB, {vit_ms:.3f} ms",
           (f"{vit_bytes / MB:.1f}", f"{vit_ms:.2f}") == ("65.4", "0.96"))
    record("A5", "shares: cortex, cerebellum, Helix S1, 7B planner + VPA", None,
           "19%, 80%, 1.1%, 99.74%",
           f"{shares[0]:.1f}%, {shares[1]:.1f}%, {shares[2]:.2f}%, {shares[3]:.3f}%",
           (f"{shares[0]:.0f}", f"{shares[1]:.0f}", f"{shares[2]:.1f}", f"{shares[3]:.2f}")
           == ("19", "80", "1.1", "99.74"))


CHECKS = [check_prop1_table1, check_prop3_thermal, check_prop4_speed, check_lemma1_conformal,
          check_prop6_prop7_vicreg, check_prop8_jitter, check_derived_figures]


def main():
    for check in CHECKS:
        try:
            check()
        except AssertionError as err:
            record(check.__name__, f"stopped: {err}", None, "--", "--", False)

    print(f"Python {platform.python_version()}, NumPy {np.__version__}, seed {SEED}")
    rows = [("id", "statement", "seed", "expected", "observed", "result")]
    rows += [(r.id, r.statement, r.seed, r.expected, r.observed,
              "pass" if r.passed else "FAIL") for r in RESULTS]
    widths = [max(len(row[i]) for row in rows) for i in range(len(rows[0]))]
    for row in rows:
        print("  ".join(cell.ljust(w) for cell, w in zip(row, widths)).rstrip())
    failed = sum(not r.passed for r in RESULTS)
    print(f"{len(RESULTS)} checks, {len(RESULTS) - failed} passed, {failed} failed")
    return 1 if failed else 0


if __name__ == "__main__":
    sys.exit(main())
\end{lstlisting}
\fi

\end{document}